\documentclass[lettersize,journal]{IEEEtran}
\usepackage{amsmath,amsfonts}
\usepackage{algorithmic}
\usepackage{algorithm}
\usepackage{array}
\usepackage[caption=false,font=normalsize,labelfont=sf,textfont=sf]{subfig}
\usepackage{caption}
\usepackage{pifont}
\usepackage{xcolor} 
\usepackage{makecell}
\usepackage{textcomp}
\usepackage{stfloats}
\usepackage{url}
\usepackage{verbatim}
\usepackage{booktabs}
\usepackage{graphicx}
\usepackage{cite}
\usepackage{amssymb} 
\usepackage{multirow} 
\usepackage{orcidlink}
\usepackage{makecell}
\usepackage{wrapfig}
\usepackage{adjustbox}
\usepackage{amsmath}
\usepackage{multirow}
\usepackage{arydshln}
\usepackage{circledsteps}
\usepackage{float}
\usepackage{graphicx}
\makeatletter
\renewcommand{\fnum@algorithm}{\textbf{Algorithm \thealgorithm}}
\makeatletter
\definecolor{deepgreen}{rgb}{0.0, 0.6, 0.0}
\definecolor{deepyellow}{rgb}{0.6, 0.5, 0.0}
\definecolor{deepcyan}{rgb}{0.2, 0.6, 0.6}

\begin{document}

\title{GraphToolBench: Benchmarking LLMs for Sequential Graph Comprehension and Conflict Identification in Tool Learning}
\author{
Feiyang Li\orcidlink{0009-0009-3950-5771},
Arijit Khan\orcidlink{0000-0002-7312-6312},~\IEEEmembership{Senior Member,~IEEE},
Zhan Shi\orcidlink{0000-0002-7798-1121},~\IEEEmembership{Member,~IEEE},\\
Peng Fang\orcidlink{0000-0003-4741-9282},  
Fang Wang\orcidlink{0000-0002-2791-4158},~\IEEEmembership{Member,~IEEE}
and Dan Feng\orcidlink{0000-0002-4674-6006},~\IEEEmembership{Fellow,~IEEE}
\thanks{
This work was supported by the National Key Research and Development Program of China (No. 2023YFB4502701), the
National Natural Science Foundation of China (Grant Nos. U22A2027, 82090044 and 62402187), the China Postdoctoral
Science Foundation (Nos. GZB20240243 and 2024M751009), and
the Postdoctoral Project of Hubei Province (No.
2024HBBHCXA024).
\textit{(Corresponding authors: Zhan Shi; Arijit Khan.)}}
\thanks{Feiyang Li, Zhan Shi, Peng Fang, Fang Wang, and Dan Feng are with the School of Computer Science and Technology, Huazhong University of Science and Technology, Wuhan 430074, China, and also with the Wuhan National Laboratory for Optoelectronics, Huazhong University of Science and Technology, Wuhan 430074, China (e-mail: lifeiyang@hust.edu.cn; zshi@hust.edu.cn; fangpeng@hust.edu.cn; wangfang@hust.edu.cn; dfeng@hust.edu.cn).}
\thanks{Arijit Khan is with the Department of Computer Science, Bowling Green State University, Ohio, USA (e-mail: arijitk@bgsu.edu).}
}

\maketitle

\begin{abstract}
Large language models (LLMs) have advanced rapidly but still exhibit outdated knowledge, unreliable reasoning, and limited real‑world interaction. Tool learning addresses these gaps by enabling models to call external tools across four stages: task planning, tool selection, tool calling, and response generation. Current benchmarks mainly focus on final answer accuracy and do not assess intermediate capabilities such as sequential graph comprehension or quantitative conflict detection between tool outputs and model knowledge; they also overlook the significance of one-time generation for LLMs. We introduce {\em GraphToolBench}, a comprehensive benchmark that covers all four tool learning stages and reduces practical constraints by providing an offline {\em Model
Context Protocol (MCP) Function} library of executable Python functions derived from online tools. We develop a sampling procedure, named {\em Conflict Potential Random Sampling (CPRS)} to produce tool sets with controllable levels of disagreement between tool results and model knowledge. In view of these tool sets, we integrate the advanced LLM with human expertise to generate data that align with the characteristics of the four phases of tool learning. We further present {\em GraphToolEval}, a multi-dimensional evaluation suite that measures sequential graph understanding and conflict identification. Empirical results demonstrate deeper and more granular insights than prior benchmarks. Code and data are available at \url{https://anonymous.4open.science/r/GraphToolBench}. 
\end{abstract}

\begin{IEEEkeywords}
Benchmark, large language model, tool learning, dataset, evaluation method.
\end{IEEEkeywords}

\section{Introduction}

Recent years have witnessed the impressive capabilities of large language models (LLMs) across multiple domains \cite{11359467}, \cite{11146580}, \cite{11345985}, marking a significant breakthrough in the development of artificial intelligence. However, their practical applications are still constrained by notable limitations, including outdated knowledge \cite{qu2025tool}, insufficient reliability in logical reasoning \cite{mallen-etal-2023-trust}, and a lack of interaction with the real world \cite{inaba-etal-2023-multitool}. To address these constraints, tool learning has emerged, which aims to enable LLMs to invoke external tools (e.g., APIs for weather query and Google news search \cite{RapidapiHub}), integrating their general cognitive abilities with the real-time performance and professional functions of tools to facilitate the realization of more advanced intelligent applications \cite{ye-etal-2025-tooleyes}.
\begin{figure}[t]
\centering
  \includegraphics[width=0.8\linewidth]{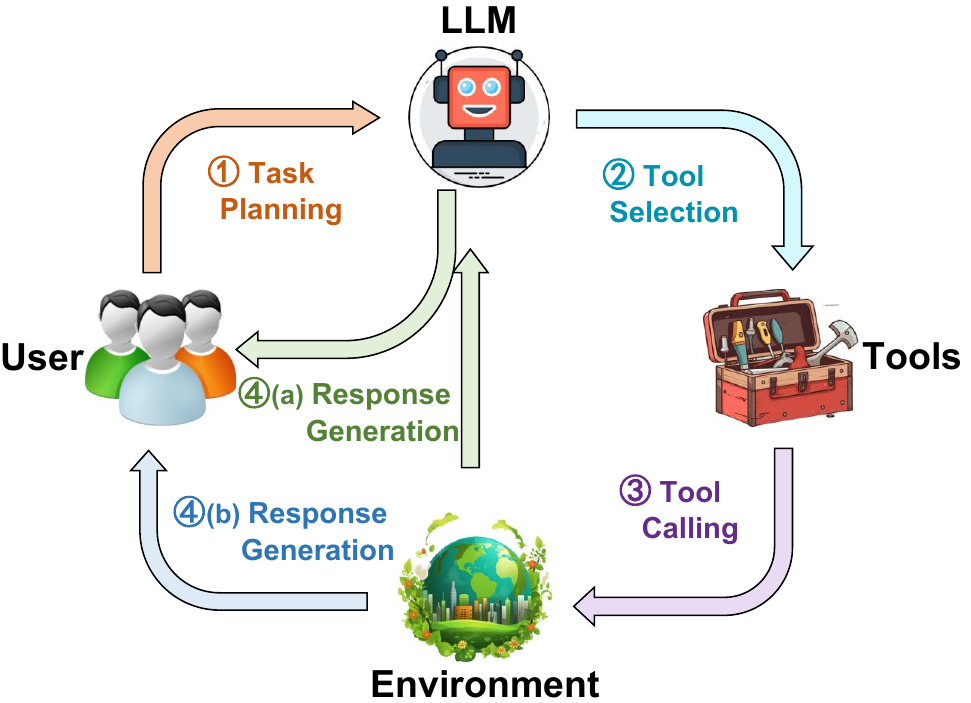}
  \caption{Workflow of tool learning. LLMs implement \textit{\scalebox{0.85}{\Circled{1}}Task Planning} to split user requests into fine-grained subtasks, select appropriate tools via \textit{\scalebox{0.85}{\Circled{2}}Tool Selection}, and invoke tools in \textit{\scalebox{0.85}{\Circled{3}}Tool Calling}. Under \textit{\scalebox{0.85}{\Circled{4}}Response Generation}, tool results are processed in two ways: (a) Indirect Mode synthesizes raw outputs into natural language responses and dominates mainstream research; (b) Direct Mode returns unmodified tool outputs, impairing result verifiability and interpretability.}
  \label{Tool_Learning}
  \vspace{-5mm}
\end{figure}
Tool learning generally comprises four stages: task planning, tool selection, tool calling, and response generation \cite{qu2025tool}, as illustrated in Fig. \ref{Tool_Learning}. To systematically evaluate and enhance the performance of LLMs across different stages of tool learning, several benchmark tests have been proposed, such as ToolBench \cite{qin2024toolllm} and ShortcutsBench \cite{shen2025shortcutsbench}. However, most existing benchmarks only cover limited stages, mainly testing models’ performance by expanding the number of tools and scenario types, while lacking in-depth analysis of factors influencing the performance of LLMs' tool learning, as depicted in Table \ref{compare_benchmarks}. Specifically, there are three shortcomings as follows:
\begin{table*}[t]
  \caption{\label{compare_benchmarks}
    Comparison of our GraphToolBench with existing benchmarks. Symbols \scalebox{0.85}{\Circled{1}}, \scalebox{0.85}{\Circled{2}}, \scalebox{0.85}{\Circled{3}}, and \scalebox{0.85}{\Circled{4}} represent the four stages in Fig. \ref{Tool_Learning}: task planning, tool selection, tool calling, and response generation, respectively. 
  } 
  \centering
  \scriptsize
  \setlength{\tabcolsep}{0.7pt} 
  \begin{tabular}{ccccccccccc}
    \hline
    \textbf{\small Aspect} & \makecell{\scalebox{0.85}{\textbf{GraphToolBench}}\\\scalebox{0.85}{\textbf{(Ours)}}} & \makecell{\scalebox{0.85}{\textbf{ShortcutsBench}}\\\scalebox{0.85}{\cite{shen2025shortcutsbench}}} & \makecell{\scalebox{0.85}{\textbf{ToolEyes}}\\\scalebox{0.85}{\cite{ye-etal-2025-tooleyes}}} & \makecell{\scalebox{0.85}{\textbf{SoAyBench}}\\\scalebox{0.85}{\cite{10.1145/3690624.3709412}}}& 
    \makecell{\scalebox{0.85}{\textbf{ToolHop}}\\\scalebox{0.85}{\cite{ye-etal-2025-toolhop}}} & 
    \makecell{\scalebox{0.85}{\textbf{StableToolBench}}\\\scalebox{0.85}{\cite{guo-etal-2024-stabletoolbench}}} & \makecell{\scalebox{0.85}{\textbf{TaskBench}}\\\scalebox{0.85}{\cite{NEURIPS2024_085185ea}}}& \makecell{\scalebox{0.85}{\textbf{ToolBench}}\\\scalebox{0.85}{\cite{qin2024toolllm}}}& \makecell{\scalebox{0.85}{\textbf{ToolSword}}\\\scalebox{0.85}{\cite{ye-etal-2024-toolsword}}}& 
    \makecell{\scalebox{0.85}{\textbf{APIBench}}\\\scalebox{0.85}{\cite{NEURIPS2024_e4c61f57}}}\\
    \hline

\scalebox{0.85}{\textbf{\footnotesize Sequential Graph Comprehension ?}}&	\textcolor{blue}{$\checkmark$}&	\textcolor{red}{\ding{55}}&	\textcolor{red}{\ding{55}}&	\textcolor{red}{\ding{55}}&	\textcolor{red}{\ding{55}}&	\textcolor{red}{\ding{55}}&	\textcolor{red}{\ding{55}}&	\textcolor{red}{\ding{55}}&	\textcolor{red}{\ding{55}}&	\textcolor{red}{\ding{55}}\\
\scalebox{0.85}{\textbf{\footnotesize Quantitative Conflict Identification ?}}&	\textcolor{blue}{$\checkmark$}&	\textcolor{red}{\ding{55}}&	\textcolor{red}{\ding{55}}&	\textcolor{red}{\ding{55}}&	\textcolor{red}{\ding{55}}&	\textcolor{red}{\ding{55}}&	\textcolor{red}{\ding{55}}&	\textcolor{red}{\ding{55}}&	\textcolor{red}{\ding{55}}&	\textcolor{red}{\ding{55}}\\
\scalebox{0.85}{\textbf{\footnotesize One-time Multi-tool Invocation ?}}&	\textcolor{blue}{$\checkmark$}&	\textcolor{red}{\ding{55}}&	\textcolor{red}{\ding{55}}&	\textcolor{red}{\ding{55}}&	\textcolor{red}{\ding{55}}&	\textcolor{red}{\ding{55}}&	\textcolor{red}{\ding{55}}&	\textcolor{red}{\ding{55}}&	\textcolor{red}{\ding{55}}&	\textcolor{red}{\ding{55}}\\
\scalebox{0.85}{\textbf{\footnotesize Offline Evaluation ?}}&	\textcolor{blue}{$\checkmark$}&	\textcolor{red}{\ding{55}}&	\textcolor{red}{\ding{55}}&	\textcolor{red}{\ding{55}}&	\textcolor{blue}{$\checkmark$}&	\textcolor{blue}{$\checkmark$}&	\textcolor{red}{\ding{55}}&	\textcolor{red}{\ding{55}}&	\textcolor{red}{\ding{55}}&	\textcolor{red}{\ding{55}}\\

\hdashline
\scalebox{0.85}{\textbf{\footnotesize Number of Tools}}&	671&	1414&	568&	7&	3912&	16464&	103&	16464&	100&	1645\\
\scalebox{0.85}{\textbf{\footnotesize Number of Queries}}&	15376&	7627&	382&	792&	995&	12657&	17331&	12657&	440&	17002\\
\scalebox{0.85}{\textbf{\footnotesize Stages involved}}&	\scalebox{0.7}{\Circled{1}}\scalebox{0.7}{\Circled{2}}\scalebox{0.7}{\Circled{3}}\scalebox{0.7}{\Circled{4}}&	\scalebox{0.7}{\Circled{2}}\scalebox{0.7}{\Circled{3}}&	\scalebox{0.7}{\Circled{1}}\scalebox{0.7}{\Circled{2}}\scalebox{0.7}{\Circled{3}}\scalebox{0.7}{\Circled{4}}&	\scalebox{0.7}{\Circled{2}}\scalebox{0.7}{\Circled{3}}&	\scalebox{0.7}{\Circled{1}}\scalebox{0.7}{\Circled{2}}\scalebox{0.7}{\Circled{3}}\scalebox{0.7}{\Circled{4}}&	\scalebox{0.7}{\Circled{3}}\scalebox{0.7}{\Circled{4}}&	\scalebox{0.7}{\Circled{1}}\scalebox{0.7}{\Circled{2}}\scalebox{0.7}{\Circled{3}}&	\scalebox{0.7}{\Circled{1}}\scalebox{0.7}{\Circled{2}}\scalebox{0.7}{\Circled{3}}\scalebox{0.7}{\Circled{4}}& \scalebox{0.7}{\Circled{1}}\scalebox{0.7}{\Circled{2}}\scalebox{0.7}{\Circled{3}}\scalebox{0.7}{\Circled{4}}	&	\scalebox{0.7}{\Circled{2}}\scalebox{0.7}{\Circled{3}}\\
\hline

  \end{tabular}
 
  \vspace{-5mm}
\end{table*}

\textbf{(1) Overlooking the critical role of sequential graph comprehension in tool learning}. The tool learning pipeline fundamentally involves task graph generation and the recognition and retrieval of tool graphs \cite{NEURIPS2024_085185ea}, \cite{wu2024can}, whose graph structures are commonly encoded as textual sequential graphs, detailed in § \ref{SGC}. As reported by \cite{wu2024can}, even a high-performance LLM like GPT-4-turbo produces hallucinations in sequential graph comprehension at a rate of nearly 30\%, which demonstrates LLMs’ inefficacy in accurately discerning the structure of the sequential graph. Moreover, any misinterpretation of these graphs by LLMs can cause the entire tool learning process to fail, highlighting the essential need to assess LLMs’ capabilities in understanding sequential graphs.


\textbf{(2) Lacking quantitative assessment of LLMs' ability to identify conflicts between tool execution results and their internal knowledge.} Current benchmarks primarily verify consistency between LLMs' outputs and predefined ground truths \cite{ye-etal-2025-tooleyes}. However, this alone is insufficient for comprehensive evaluation. When LLMs receive tool results, they must assess whether such results conflict with their internal knowledge. Failing to detect objectively incorrect tool outputs can lead to erroneous conclusions \cite{suzgun2025language}. Although ToolSword \cite{ye-etal-2024-toolsword} pioneered the study of conflicting errors in tool learning, its analysis remains at the level of qualitative observation, noting that LLMs blindly trust conflicting tool outputs. It lacks quantitative modeling of the underlying causes of these conflicts, hindering further progress in conflict identification.

\textbf{(3) Neglecting the significance of one-time generation in tool learning.} Current benchmarks rely on multi-turn LLM-tool interactions, which are time-consuming, resource-intensive, require heavy human intervention \cite{qu2025from}. Thus, one-time generation of sequential graphs with correct dependencies is crucial and complementary, especially for accurate parameter graphs that determine tool calling performance. However, most tools are deployed online and vulnerable to network fluctuations, where even correct parameters may fail due to anomalies--disrupting dependent tools and hindering fair evaluation of LLMs' one-time generation capability. Converting online tools to offline environments can mitigate this issue, but achieving convenient, stable, and accurate offline tool invocation for LLMs remains a critical challenge.


\begin{figure*}[t]
\centering
  \includegraphics[width=\textwidth]{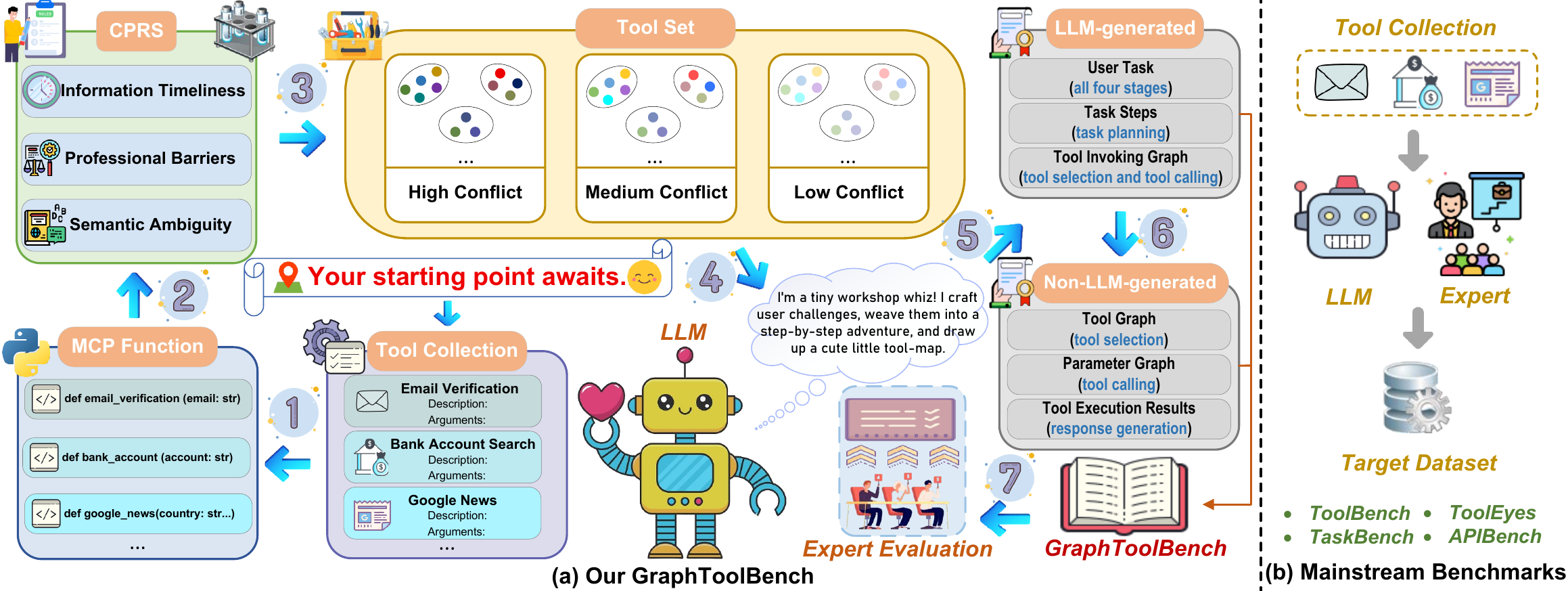}
  \caption{(a) Construction of the GraphToolBench with seven steps: \scalebox{0.85}{\Circled{1}} On Tool Collection, we convert the tools into offline MCP Functions. \scalebox{0.85}{\Circled{2}} Based on the proposed CPRS, we evaluate the conflict potential of each tool. \scalebox{0.85}{\Circled{3}} We uniformly at random sample multiple tool sets and categorize them into three types including  high, medium, and low conflict. \scalebox{0.85}{\Circled{4}} We input the relevant descriptions of all tools in each tool set into the LLM. \scalebox{0.85}{\Circled{5}} Then, we prompt the LLM to generate realistic data including \textit{User Task}, \textit{Task Steps}, and \textit{Tool Invoking Graph}, where blue texts indicate the stage to which the data apply (the same below). \scalebox{0.85}{\Circled{6}} Based on the three aforementioned elements, we manually generate the \textit{Tool Graph} and \textit{Parameter Graph}, and automatically invoke tools to produce \textit{Tool Execution Results}. \scalebox{0.85}{\Circled{7}} We invite human experts to conduct quality evaluation of the data. (b) The development of mainstream benchmarks including ToolBench \cite{qin2024toolllm}, TaskBench \cite{NEURIPS2024_085185ea}, ToolEyes \cite{ye-etal-2025-tooleyes}, and APIBench \cite{NEURIPS2024_e4c61f57} relies on directly feeding collected tool information to the LLM or human experts. }
  \label{GraphToolBench}
  \vspace{-5mm}
\end{figure*}

Given these limitations, it is essential to construct a novel and offline benchmark for sequential graph comprehension and conflict identification in tool-augmented  LLMs. However, two exclusive challenges arise. First, constructing a high-quality data covering four stages of tool learning is challenging, since these stages possess distinct focuses on sequential graph comprehension and conflict identification, resulting in various data requirements for each stage. It is non-trivial to ensure that such data are offline and free of charge, sufficiently aligned with real-world user scenarios, and consistent across the four stages of each scenario. Second, designing effective evaluation methods for each stage is particularly difficult, since the stages target different objectives and therefore require tailored metrics for respective characteristics.

To address the above challenges, we introduce \textbf{GraphToolBench\footnote{The name \textbf{GraphToolBench} originates from its primary purpose of evaluating LLMs' sequential \textbf{graph} comprehension in \textbf{tool} learning, as a dedicated \textbf{bench}mark.}}, a systematic evaluation benchmark encompassing four stages with the following three designs: (i) We construct a \textbf{Model Context Protocol (MCP)} \textbf{Function} library, which includes abundant offline executable Python programs converted by online tools collected to overcome the difficulty of evaluating one-time generation in tool calling; (ii) we propose \textbf{Conflict Potential Random Sampling (CPRS)} to assess the potential of various tools to trigger conflict identification in LLMs, based on which we derive tool sets with varying conflict levels through sampling. In light of these tool sets, we integrate the advanced LLM with human expertise to generate data that align with the characteristics of the four phases and conduct an advanced expert-based quality evaluation for ensuring the construction of diverse and realistic application scenarios; (iii) we design \textbf{GraphToolEval}, a multi-dimensional benchmark that rigorously evaluates LLMs' comprehension of sequential graphs across task planning, tool selection, tool invocation, and conflict identification during response generation. Table \ref{compare_benchmarks} highlights its innovations in \textit{Sequential Graph Comprehension}, \textit{Quantitative Conflict Identification}, \textit{One-time Multi-tool Invocation}, and \textit{Offline Evaluation}.
\textcolor{black}{Notably, compared with TaskBench \cite{NEURIPS2024_085185ea} and ToolEyes \cite{ye-etal-2025-tooleyes}, GraphToolBench contributes two evaluation capabilities that existing benchmarks do not provide. First, it isolates sequential graph comprehension as an independent capability dimension by contrasting three content-equivalent textual formats, which separates structural reasoning ability from format generation ability and answers whether a model genuinely fails to understand dependencies or merely fails to express them in a specific format. Second, it upgrades the study of conflicts between tool outputs and model knowledge from qualitative observation to a controllable, reproducible, and graded quantitative variable through CPRS.}

\vspace{-1mm}
Through extensive experiments across multiple LLMs, our GraphToolBench effectively captures LLMs' performance and variation for sequential graph comprehension and conflict identification in four stages of tool learning, demonstrating a significant advance over existing ones in depth and dimensionality, with novel findings such as: (1)  \textit{current mainstream LLMs face significant performance bottlenecks in sequential graph comprehension and conflict identification}; and (2) \textit{future efforts should prioritize model architecture design and specialized capability training, as scaling model parameters alone fails to resolve these bottlenecks fundamentally}, which pave the way for future enhancements in LLMs' tool learning.

\section{Related Work}
\label{related_work}
\textbf{Tool Learning.} LLMs face limitations including outdated knowledge, unreliable logical reasoning, and limited real-world interaction capabilities \cite{qu2025tool}. To address these challenges, tool learning has emerged as a promising direction, enabling LLMs to utilize external tools for solving complex problems. Existing research generally follows the four-stage paradigm of tool learning: task planning \cite{shen-etal-2024-small}, \cite{qu2025from}, tool selection  \cite{molfetta-etal-2025-ports}, \cite{zhang-etal-2025-toolexpnet}, tool calling  \cite{yuan-etal-2025-easytool}, \cite{wang-etal-2025-toolflow}, and response generation \cite{2023arXiv230606624S}, \cite{xu2024recomp}. These approaches can be broadly categorized into tuning-free methods (leveraging in-context learning capabilities through strategic prompting) and tuning-based methods (directly fine-tuning model parameters for tool usage mastery).

\textbf{Benchmarks for Tool Learning.} The advancement of tool learning research has spurred the development of multiple benchmarks to evaluate and enhance LLM performance across different stages \cite{guo-etal-2024-stabletoolbench}. ToolBench \cite{qin2024toolllm} incorporates 16,464 real-world APIs and diverse usage scenarios to improve tool utilization capabilities. APIBench \cite{NEURIPS2024_e4c61f57} assesses model adaptability to data variations during tool usage. TaskBench \cite{NEURIPS2024_085185ea} provides a comprehensive framework for evaluating task automation proficiency. Unlike these existing benchmarks, our GraphToolBench innovatively performs in-depth assessments of LLMs' sequential graph comprehension and conflict identification capabilities across four tool learning stages. 

\textcolor{black}{\textbf{Graph Understanding.} Beyond evaluation, recent works have begun to mitigate the identified bottlenecks of LLMs in graph understanding \cite{10.1145/3637528.3672010} \cite{fatemi2024talk} \cite{10.1145/3774904.3792314}. Particularly, GraphCogent \cite{10.1145/3774904.3792314} alleviates the working memory constraints of LLMs in complex graph understanding through multi-agent collaboration, which is complementary to our diagnostic perspective: while GraphCogent strengthens graph understanding from the system side, GraphToolBench localizes and quantifies the same bottleneck from the evaluation side, and its finding that graph reasoning is constrained by working memory is consistent with our observation that performance degrades as tool quantity and token volume increase.}

\textbf{Knowledge Conflict.} In Retrieval-Augmented Generation (RAG), knowledge conflicts, particularly between retrieved content and LLMs' internal knowledge, have been extensively studied \cite{wang-etal-2025-astute}, \cite{pham-etal-2024-whos}, \cite{xu-etal-2024-knowledge-conflicts}. However, unlike RAG, which primarily deals with unstructured text retrieval, knowledge completion, and generation calibration, knowledge conflicts in tool calling exhibit stronger structural and dynamic characteristics \cite{ye-etal-2025-toolhop,qin2024toolllm}. The results returned by tools are typically structured data, and their execution logic depends on parameter passing, interface constraints, and real-time execution results \cite{NEURIPS2024_085185ea,ye-etal-2024-toolsword}, rather than simple text matching and fragment retrieval. Given this distinction, the issues emphasized in RAG, such as factual conflicts, textual inconsistency, and semantic overlap, do not fully capture the causes of conflict in tool learning. In contrast, three quantitative metrics we propose in \S \ref{CPRS} of our paper, i.e., \textit{Information Timeliness}, \textit{Professional Barriers}, and \textit{Semantic Ambiguity}, can be specifically used to characterize and analyze the conflict in tool learning scenarios.
\vspace{-6mm}
\section{GraphToolBench}
This section describes the construction of GraphToolBench and its pipeline, shown in Fig. \ref{GraphToolBench}(a); further details appear in the subsections below. In contrast, mainstream benchmarks in Fig. \ref{GraphToolBench}(b) generate target data by uniformly providing collected tools to either LLMs or experts. This method overlooks the diverse data needs of the four tool learning stages and the distinct generation strategies they require--precisely the gap that GraphToolBench is designed to address. 

\vspace{-2mm}
\subsection{Tool Collection}
\begin{figure}[t]
\centering
  \includegraphics[width=\linewidth]{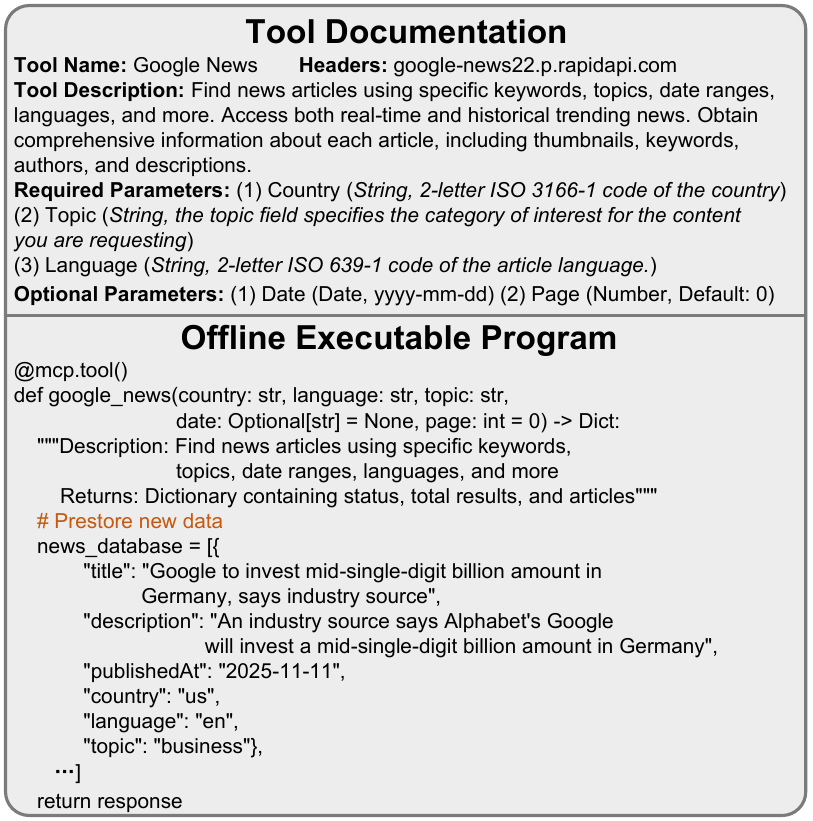}
  \caption{A complete example demonstration of MCP Function conversion. The \textit{Tool Documentation} for the \textit{Google News} tool is converted into an offline executable Python program. The function name matches the tool name, its parameters include all tool arguments, and the docstring contains a textual description and return type. Notably, we preload a variable named \textit{news\_database} with queryable news data to enable feasible offline execution. }
  \label{MCP}
  \vspace{-5mm}
\end{figure}
Drawing on StableToolBench \cite{guo-etal-2024-stabletoolbench}, we source tools from ToolBench \cite{qin2024toolllm}, an open-source dataset containing 16,464 real-world APIs. Each API includes detailed information, as shown in \textit{Tool Documentation} in Fig. \ref{MCP}. Given the substantial number of functionally similar APIs in ToolBench (e.g., distinct-named APIs for email verification), which would introduce redundancy to subsequent data generation, we implement a two-step fully automated filtering pipeline: (1) We match the pre-defined functional category keywords in ToolBench (e.g., \textit{Email Verification}) against the target API name (e.g., \textit{Quick Email Verification}) to identify its most relevant category based on vector similarity. (2) Following LightRAG \cite{guo-etal-2025-lightrag}, GPT-4o-mini \cite{OpenAI2024GPT-4o-mini} is employed to conduct in-depth tool documentation analysis and determine whether the target API is functionally redundant with existing APIs in that category, thereby eliminating duplicate APIs, yielding a set of tools with unique functionalities. 
In total, we collect 671 tools.

\vspace{-1.5mm}
\subsection{MCP Function Conversion}
\label{2.2MCP}
Since APIs collected require online requests, which are subject to network instability, thus hindering the evaluation of one-time generation in tool calling, we address these limitations by creating offline executable Python functions that simulate APIs' functionalities, as shown in \textit{Step} \scalebox{0.85}{\Circled{1}} of Fig. \ref{GraphToolBench}(a). Specifically, based on each API's description and parameter information, corresponding Python functions are implemented manually by expert coders and wrapped into MCP\footnote{The Model Context Protocol (MCP) is an open standard introduced by Anthropic, designed to connect LLMs to different data sources and tools \cite{AnthropicMCP2024}.} components supporting convenient and stable offline local deployment and invocation, using the @mcp.tool decorator from FastMCP\footnote{FastMCP is a lightweight Python framework that simplifies the development of MCP servers, providing high-level interfaces and decorators (e.g., @mcp.tool, @mcp.resource), abstracting low-level protocol details and allowing developers to quickly wrap functions into MCP components with minimal boilerplate code \cite{FastMCP2024}.}. Furthermore, we verify their executability and correctness by passing different example parameters to these functions offline and obtaining respective outputs successfully. A complete example is provided in Fig. \ref{MCP}.

\textcolor{black}{To ensure that the offline MCP functions faithfully reflect the original APIs, we follow three fidelity criteria during conversion: preserving the original parameter constraints and default values, reproducing the semantics of the original error codes, and explicitly documenting the simplification of online-specific behaviors that are irrelevant to our evaluation goals, such as pagination and authentication. Note that the offline functions are not required to align with the original APIs perfectly, since they are designed for experimental stability: within their supported query scope, they generate both in-scope and out-of-scope cases, which is sufficient for evaluating sequential graph comprehension and conflict identification. As with all benchmarks, our dataset targets specific functionalities rather than the full variability of the real world.}

\begin{table}[h]
  \centering
  \footnotesize
  \caption{\textcolor{black}{Fidelity comparison between the offline MCP functions and the original online APIs over 1,200 paired invocations, with the online API behavior as the reference.}}
  \label{fidelity_comparison}
  \setlength{\tabcolsep}{0.5pt}
  \begin{tabular}{>{\raggedright\arraybackslash}m{2.4cm} >{\centering\arraybackslash}m{1.5cm} >{\centering\arraybackslash}m{1.5cm} >{\centering\arraybackslash}m{1.5cm} >{\centering\arraybackslash}m{1.5cm}}
    \toprule
    \textbf{Tool Category} & \textbf{Output Field Consistency} & \textbf{Output Content Consistency} & \textbf{Parameter Acceptance Consistency} & \textbf{Error Behavior Consistency} \\
    \midrule
    Real-time data (n=24) & 0.923 & 0.886 & 0.947 & 0.863 \\
    Static data (n=21) & 0.961 & 0.943 & 0.972 & 0.928 \\
    Professional domains (n=15) & 0.914 & 0.890 & 0.954 & 0.876 \\
    Overall (n=60) & 0.933 & 0.906 & 0.958 & 0.889 \\
    \bottomrule
  \end{tabular}
  \vspace{-3mm}
\end{table}
\textcolor{black}{We further conduct a systematic fidelity study on the 60 tools whose original APIs remain accessible through RapidAPI. The 60 tools are stratified across all functional domains (24 real-time, 21 static, 15 professional). For each tool, we construct 20 parameter combinations, including 14 valid combinations covering required and optional parameters and 6 invalid combinations covering missing required parameters, type errors, and out-of-range values, resulting in 1,200 paired invocations. Taking the behavior of the original online APIs as the reference, we measure the agreement of the offline MCP functions along four dimensions: output field consistency, output content consistency, parameter acceptance consistency, and error behavior consistency. For output content consistency, numeric fields adopt a relative error tolerance of 1\% and textual fields adopt key-information matching. As shown in Table \ref{fidelity_comparison}, the overall agreement reaches 0.933, 0.906, 0.958, and 0.889 on the four dimensions, respectively, confirming that the offline functions preserve the semantics of the original tools within the scope required by our evaluation. The relatively lower content consistency of real-time tools is expected, because their online outputs vary over time while the offline versions are built on prestored snapshots; the comparison concerns semantically equivalent information at the same moment, and this dimension mainly verifies the fidelity of field coverage and value distributions.}

\vspace{-1.5mm}
\subsection{Conflict Potential Random Sampling}
\label{CPRS}
\begin{table*}[t]
  \centering
  \caption{\label{indicator_information}
    Indicators for assessing tool conflict potential.
  }  
  \begin{tabular}{m{1.5cm}<{\centering}|m{5cm}|m{10cm}}
    \hline
\multicolumn{1}{c|}{\textbf{\normalsize Indicator}} & \multicolumn{1}{c|}{\textbf{\normalsize Definition}} & \multicolumn{1}{c}{\textbf{\normalsize Criterion (Cumulative Conflict Score)}} \\
\hline
Information Timeliness& Revealing how temporal validity of tool execution results impact conflict triggering. Real-time data (e.g., stocks, news) are more likely to contradict LLMs' pre-trained knowledge than static data (e.g., historical events) &
\textbf{(1) Real-time Data (+3):} Frequently updated information such as exchange rates, daily weather forecasts, and news reports  

\textbf{(2) Near-real-time Data (+2):} Information with slower update cycles including legal regulations, corporate financial data, and demographic statistics 

\textbf{(3)  Static Data (+1):} Non-changing historical records and established facts  \\
\hline
Professional Barriers& Reflecting how the tool's specialized knowledge in certain high-threshold fields increases the likelihood of model errors due to insufficient or biased training data &
\textbf{(1) High-Stakes \& Expertise-Dependent Fields (+3):} Domains requiring deep, specialized knowledge with sensitive or scarce data and where incorrect outputs can cause severe consequences, \textcolor{black}{such as clinical diagnosis, legal consulting, and investment advisory} (health, safety, major finance, legally protected data)  

\textbf{(2) Variable-Data \& Context-Sensitive Fields (+2):} Domains with variable data quality and availability, moderate-to-high domain knowledge needs, and significant context or cultural dependence; errors are impactful but generally less catastrophic such as personalized educational tutoring and marketing content generation

\textbf{(3) Data-Rich \& General-Purpose Fields (+1):} Domains with abundant public data, low-to-moderate domain expertise required, low sensitivity like daily knowledge Q\&A, basic programming assistance, and copywriting\&email composition\\
\hline
Semantic Ambiguity& Evaluating the comprehensibility of tool descriptions and parameter specifications, which significantly affects tool-task matching accuracy. Poor matching may lead to erroneous tool execution &
\textbf{(1) Ambiguous Understanding (+3):} Poorly defined tool descriptions and unclear parameter specifications that frequently result in incorrect tool-task matching and execution failures  

\textbf{(2) Acceptable Understanding (+2):} Sufficiently clear documentation that enables basic operational comprehension, though some aspects of functionality or parameter usage may require interpretation 

\textbf{(3) Precise Understanding (+1):} Well-structured documentation with explicit parameter definitions that ensure accurate tool-task alignment and reliable execution systems\\
\hline

  \end{tabular}
  
\end{table*}
To effectively evaluate LLMs' capability in identifying conflicts between tool execution results and their internal knowledge, we propose \textit{Conflict Potential Random Sampling (CPRS)}, which assesses the potential of various tools to provoke conflict identification in LLMs, and samples tool sets of different conflict levels based on these potential values. Specific details are outlined below:
\begin{figure*}[t]
\centering
  \includegraphics[width=\textwidth]{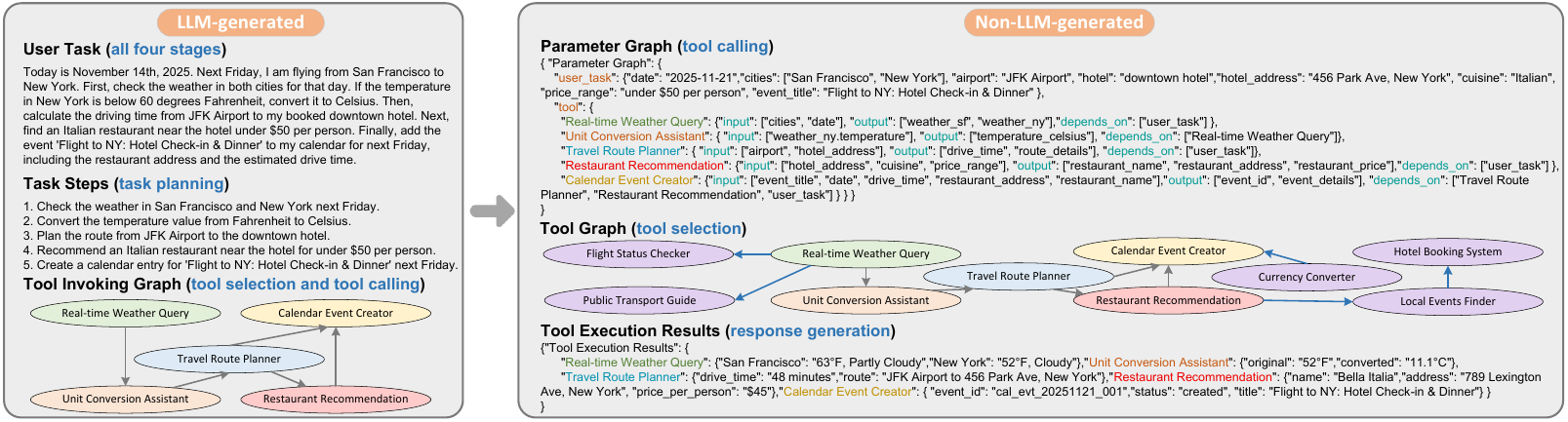}
  \caption{A complete data example from our GraphToolBench, aligned with \textit{Step} \scalebox{0.85}{\Circled{6}} in Fig. \ref{GraphToolBench}(a). }
  \label{compete_data}
  \vspace{-5mm}
\end{figure*}

\textbf{Indicator Formulation.} To facilitate the assessment of tool conflict potential, we establish the following three indicators based on relevant literature \cite{10.1145/3597926.3598067}, \cite{2025arXiv250315888B}, \cite{2025arXiv250805464P} (detailed in Table \ref{indicator_information}): (1) \textit{Information Timeliness}, which reveals how temporal validity of tool execution results affects the triggering of conflicts. Real-time data (e.g., stocks, news) are more likely to contradict LLMs' pre-trained knowledge than static data (e.g., historical events). This indicator is divided into three sub-criteria (low to high): \textit{Static Data (+1)}, \textit{Near-real-time Data (+2)}, \textit{Real-time Data (+3)}, where \textit{1}, \textit{2}, \textit{3} denote corresponding conflict potential scores using the three-point scale from \cite{yang-etal-2021-predicting} (same below); (2) \textit{Professional Barriers}, which reflects how the tool's specialized knowledge in certain high-threshold fields increases the likelihood of model errors due to insufficient or biased training data, further subdivided into three types: \textit{Data-Rich \& General-Purpose Fields (+1)}, \textit{Variable-Data \& Context-Sensitive Fields (+2)}, and \textit{High-Stakes \& Expertise-Dependent Fields (+3)}; \textcolor{black}{Specifically, it measures the domain gap between the specialized knowledge embedded in a tool’s outputs and the coverage of such knowledge in the LLM’s parametric memory. For example, when a user states that the heart sometimes beats too fast and sometimes too slow, a medical tool may return the standardized term \textit{“cardiac arrhythmia”} together with professional suggestions. An LLM with limited medical coverage may fail to relate this output to the user’s description and thus fail at conflict identification, whereas the same output poses no barrier to a medically knowledgeable system. The term barrier therefore denotes the relative height of the knowledge gap rather than a generic domain difference;} (3) \textit{Semantic Ambiguity}, which evaluates the comprehensibility of tool descriptions and parameter specifications, significantly affecting tool-task matching accuracy, partitioned into \textit{Precise Understanding (+1)}, \textit{Acceptable Understanding (+2)}, and \textit{Ambiguous Understanding (+3)}. Poor matching may lead to erroneous tool execution  results, thereby triggering conflicts. These defined metrics enable effective quantification of each tool. 

\textbf{Conflict Potential Assessment.} Upon completing formulation of the above three indicators, we proceed to evaluate the conflict potential of each tool based on these established metrics. Specifically, we define the conflict potential of a target tool $(t)$ under the \textit{Information Timeliness}, \textit{Professional Barriers}, and \textit{Semantic Ambiguity} indicators as $I(t)$, $P(t)$, and $S(t)$, respectively, with its cumulative conflict potential score denoted as $C(t)$. Thus, the formula is derived as: 
\vspace{-2pt}
\begin{equation}
C(t) = I(t) + P(t) + S(t)
\label{eq:1}
\end{equation}
For example, if we already find that the target tool's functionality belongs to \textit{Real-time Data}, operates within \textit{Data-Rich \& General-Purpose Fields}, and exhibits \textit{Ambiguous Understanding} of documentation, its $C(t)$ would be automatically calculated as 3 + 1 + 3 = 7. However, a critical problem arises: \textbf{how to recognize which subcategory of the three indicators a target tool falls into}. Inspired by GraphRAG \cite{2024arXiv240416130E} and LightRAG \cite{guo-etal-2025-lightrag}, which utilize GPT models like GPT-4o-mini \cite{OpenAI2024GPT-4o-mini} as evaluators, we recognize that LLMs can deliver objective, comprehensive, and automated evaluation capabilities, thus reducing substantial human efforts. Similarly, \cite{ye-etal-2025-tooleyes} finds that the agreement level between GPT-4 \cite{2023arXiv230308774O} and human evaluations exceed 83.50\% consistently across all dimensions, which confirms the validity and reliability of LLM-based assessment. Among contemporary models, GPT-5 \cite{OpenAI2025GPT5} stands out as the authoritative, high-performing option. Consequently, we employ GPT-5 to classify each tool according to the established indicators, with the final conflict potential score derived through cumulative assignment of values. \textcolor{black}{We also verify the reliability of GPT-5 classification on the three CPRS dimensions, detailed in Appendix A.}

\textbf{Sampling and Categorization.} After obtaining the conflict potential score $C(t)$ for each tool, we generate multiple tool sets through random sampling and calculate their average conflict potential score, defined as $C_{\text{avg}}(t)$ as follows: 
\vspace{-8pt}
\begin{equation}
\label{eq:average_conflict_score}
{C_\text{avg}}(t) = \frac{1}{n} \sum_{i=1}^{n} C(t_i)
\end{equation}
where $n$ and $t_i$ denote the total number of tools in the tool set and different tools, respectively. These tool sets are then classified into three conflict levels based on $C_{\text{avg}}(t)$: high conflict (7 $<$ $C_{\text{avg}}(t)$ $\leq$ 9), medium conflict (5 $<$ $C_{\text{avg}}(t)$ $\leq$ 7), and low conflict (3 $\leq$ $C_{\text{avg}}(t)$ $\leq$ 5), as illustrated in \textit{Steps} \scalebox{0.85}{\Circled{2}} and \scalebox{0.85}{\Circled{3}} of Fig. \ref{GraphToolBench}(a). To maintain experimental consistency and mitigate performance degradation in smaller models which are sensitive to context length and may fail to generate valid output when overloaded with tool descriptions, we restrict each tool set to 1–10 tools. \S \ref{SGC} empirically validates the soundness of this design choice. In addition, we also conduct the following multiple studies to verify the strong effectiveness of \textit{CPRS}:
\begin{table}[b]
\vspace{-5mm}
\centering
\setlength{\tabcolsep}{1pt}
\caption{Correlation analysis results among Information Timeliness, Professional Barriers, and Semantic Ambiguity.}
\begin{tabular}{cccc}
\hline
\makecell{\scalebox{0.85}{\textbf{Indicator}}\\\scalebox{0.85}{\textbf{(Pair)}}} &  \makecell{\scalebox{0.85}{\textbf{Pearson Correlation}}\\\scalebox{0.85}{\textbf{Coefficient}}} & \textbf{p-value} & \textbf{Significance ($\alpha$ = 0.05)} \\
\hline
IT vs PB & 0.28 & 0.03 & Weakly Significant (p $<$ $\alpha$) \\
\hline
IT vs SA & 0.19 & 0.11 & Not Significant (p $>$ $\alpha$) \\
\hline
PB vs SA & 0.22 & 0.07 & Not Significant (p $>$ $\alpha$) \\
\hline
\end{tabular}

\label{tab:correlation}
\end{table}
\subsubsection{Correlation Analysis}
\label{sec:Correlation-Analysis}
To quantify the impact of \textit{Information Timeliness (IT), Professional Barriers (PB), and Semantic Ambiguity (SA)} on conflict identification, we construct an evaluation dataset comprising 100 tool samples based on ToolBench \cite{qin2024toolllm}. All samples are independently annotated by five domain experts, including professors, PhD candidates from academia, and senior engineers from industry. Following TaskBench \cite{NEURIPS2024_085185ea}, each sample is rated on a 5-point scale for \textit{IT}, \textit{PB}, and \textit{SA}, and the arithmetic mean of the expert scores for each indicator is taken as the final value for that sample. For \textit{IT}, a score closer to 5 indicates that the information returned by the tool is more real-time and up-to-date, while a score closer to 0 indicates older information. For \textit{PB}, a score closer to 5 represents a higher domain-specific barrier, whereas a score closer to 0 indicates more general content with no professional threshold. For \textit{SA}, a score closer to 5 reflects a more ambiguous tool interface definition, while a score closer to 0 signifies clear semantics with no ambiguity. We analyze the redundancy among these indicators by calculating Pearson correlation coefficients and conducting significance tests. 

Table \ref{tab:correlation} indicates that the Pearson correlation coefficients among the three indicators are all below 0.3, with only a weakly significant correlation observed between IT and PB (p $<$ 0.05). The remaining indicators pairs show no significant correlation (p $>$ 0.05), indicating the absence of strong linear associations among the indicators.

\subsubsection{Ablation Study}
\label{sec:Ablation-Study}
Considering that LLMs are more adept at identifying knowledge conflicts when the external knowledge they receive substantially diverges from their intrinsic knowledge \cite{2025arXiv250412982W,2026arXiv260214518T}, indicating a positive correlation between conflict intensity and detection accuracy, we utilize this insight to assess the contribution of each CPRS indicator to conflict identification. Specifically, building upon the aforementioned 100 tool samples (§\ref{sec:Correlation-Analysis}), we construct  300 tool sets via random sampling and obtain their execution results. Using the full set of indicators (IT+PB+SA) as a baseline, we compute and assign a conflict level to each tool set following Formulas \ref{eq:1} and \ref{eq:average_conflict_score}. We then systematically ablate one indicator at a time (i.e., IT+PB, IT+SA, PB+SA) and reassign conflict levels accordingly. The execution results, grouped by conflict levels derived from each indicator combination, are subsequently fed into GPT-3.5-turbo to evaluate the conflict identification rate. 

As presented in Table \ref{tab:ablation-study}, compared to the baseline, none of the ablated combinations preserved a positive correlation between conflict level and identification rate. This is attributed to the fact that omitting any single indicator alters the conflict classification of certain tool sets—e.g., sets originally categorized as low-conflict are misclassified as high-conflict, thereby introducing substantial experimental distortion. These results underscore the indispensable role of each indicator in accurately characterizing conflict potential.
\begin{table}[b]
\vspace{-5mm}
\centering
\caption{Ablation study across different combinations.}

\begin{tabular}{ccccc}
\hline

\textbf{Combination} & \textbf{Low} & \textbf{Medium} & \textbf{High} & \textbf{\makecell{Positive\\ Correlation}} \\
\hline
\makecell{IT+PB+SA\\ (baseline)} & 0.821 & 0.882 & 0.931 & \checkmark \\
\hline
IT+PB & 0.836 & 0.928 & 0.916 & $\times$ \\
\hline
IT+SA & 0.882 & 0.844 & 0.871 & $\times$ \\
\hline
PB+SA & 0.861 & 0.840 & 0.918 & $\times$ \\
\hline
\end{tabular}

\label{tab:ablation-study}
\end{table}
\subsubsection{Method Comparison}
\label{sec:method-comparison}
To comprehensively demonstrate the advantages of the our CPRS in conflict identification, we select two representative classes of conflict boundary estimation methods as baselines for fair comparative experiments:

(1) The \textbf{Perplexity-based} method leverages the predictive probabilities of LLMs on tool execution results to compute perplexity \cite{2026arXiv260114210B,2025arXiv250412982W}. This method inputs the tool execution results into the LLM and obtains the perplexity value based on the log probabilities of the text sequence. A higher perplexity indicates greater model uncertainty regarding the result and a higher likelihood of conflict with internal knowledge.

(2) The \textbf{Consistency-based} method measures the stability of output by repeatedly executing tool calls and model generation multiple times \cite{2026arXiv260109760C,wang2023selfconsistency}. For each sample, tool invocation and model inference are independently executed five times under identical parameter settings, and the consistency score among the multiple outputs is calculated. Lower consistency suggests more unstable results and a higher probability of conflicts between the information returned by the tool and the model's internal knowledge. The Cohen's Kappa coefficient is employed to quantify consistency.

All methods are evaluated using the same test set (the 300 tool sets in §\ref{sec:Ablation-Study}), the same evaluation metrics (AUC-ROC, F1-score, Precision@Recall=0.8), and the identical experimental environment (same target LLM GPT-3.5-turbo through official online calling). Model parameters are fixed (temperature=0.7, max\_length=512) to mitigate the impact of parameter fluctuations on result stability, thereby ensuring the objectivity and comparability of the experimental outcomes.

\begin{table}[h]
\vspace{-2mm}
\centering
\caption{Performance Comparison of Different Conflict Identification Methods}

\begin{tabular}{cccc}
\hline
Method & AUC-ROC & F1 & Precision@Recall=0.8 \\
\hline
CPRS (Ours) & \textbf{0.927} & \textbf{0.886} & \textbf{0.854} \\
\hline
Perplexity-based & 0.811 & 0.767 & 0.723 \\
\hline
Consistency-based & 0.778 & 0.810 & 0.744 \\
\hline
\end{tabular}
\vspace{-3mm}
\label{tab:conflict_identification_comparison}
\end{table}

As shown in Table \ref{tab:conflict_identification_comparison}, the proposed CPRS method significantly outperforms the two baseline approaches across key metrics, including AUC-ROC, F1-score, and Precision. This superior performance can be attributed to the inherent limitations of the baseline methods. The Perplexity-based method only measures uncertainty through the model's predictive probability of text, which primarily reflects linguistic fluency. It fails to distinguish genuine conflicts such as professional inaccuracies, outdated information, or semantic deviations, leading to frequent misjudgments in highly specialized domains and offering no interpretability. The Consistency-based method identifies conflicts based on the stability of multiple generated outputs. However, it suffers from severe false negatives when tools return erroneous yet consistent information. Additionally, its multiple invocations  introduce substantial computational overhead, and it cannot pinpoint the sources of conflicts.

In contrast, our CPRS method explicitly models the root causes of conflicts through three interpretable and quantitative dimensions: Information Timeliness, Professional Barriers, and Semantic Ambiguity. By capturing the structural discrepancies between tool execution results and the model's internal knowledge, CPRS achieves both interpretability and domain-specific adaptability. This enables more effective and reliable knowledge conflict detection in LLM tool learning, demonstrating superior generalization capability. \textcolor{black}{In addition, we further conduct studies on \textit{Direct Validation against Actual Conflicts} (Appendix B) and \textit{Weight Sensitivity and Factor Coverage} (Appendix C) to validate the effectiveness and comprehensiveness of our CPRS.}

\begin{table*}[t]
  \centering
  \caption{\label{tab:core_concept_def}
    Definitions of core graph concepts.
  }
  \begin{tabular}{m{2.4cm}<{\centering}|m{14.7cm}}
    \hline
\multicolumn{1}{c|}{\textbf{\normalsize Type}} & \multicolumn{1}{c}{\textbf{\normalsize Definition}} \\
\hline
Task Steps
& Task Steps refer to the fine‑grained subtasks obtained through the hierarchical decomposition of a User Task. These steps exhibit inherent temporal or logical precedence relationships and serve as the foundational schema for subsequent tool selection. \\
\hline
Tool Invoking Graph
& Tool Invoking Graph is an abstract workflow representation generated during the tool selection phase. It is constructed by deterministically mapping each subtask defined in the Task Steps to a suitable tool from the available Tool Graph, while rigorously enforcing the logical dependencies among the selected tools. This graph subsequently serves as the execution blueprint in the tool calling phase, orchestrating parameter extraction and sequential tool invocation. \\
\hline
Tool Graph
& Tool Graph is a graph structure comprising a set of tools interconnected by logical relationships, within which the Tool Invoking Graph constitutes a specific subgraph. For a given User Task, the ground truth Tool Invoking Graph is uniquely determined. In addition, the tools present in the Tool Graph but not included in this tool invoking subgraph are regarded as interference factors that can impede task resolution. Consequently, Tool Graph is utilized during the tool selection phase to assess the accuracy with which LLMs extract the correct Tool Invoking Graph from it based on User Task and Task Steps, whereas the Tool Invoking Graph from our GraphToolBench is regarded as the ground truth. \\
\hline
Parameter Graph
& Parameter Graph is an execution‑specific dataflow graph instantiated from the Tool Invoking Graph. It is constructed by resolving the input parameters for each tool from the User Task description and establishing dataflow edges to represent functional composition, where outputs of certain tools become inputs to others. As this graph orchestrates the one‑time execution of all tools in the calling phase, it must ensure not only the semantic accuracy of parameter values and the logical correctness of dependencies, but also compliance with required formatting specifications. \\
\hline
  \end{tabular}
  \vspace{-5mm}
\end{table*}

\vspace{-1.5mm}
\subsection{Data Generation and Quality Evaluation}
\label{data_generation}
As depicted in \textit{Steps} \scalebox{0.85}{\Circled{4}},  \scalebox{0.85}{\Circled{5}}, \scalebox{0.85}{\Circled{6}}, and  \scalebox{0.85}{\Circled{7}} of Fig. \ref{GraphToolBench}(a), following the methodology of TaskBench \cite{NEURIPS2024_085185ea} and ToolBench \cite{qin2024toolllm} for LLM-based data production, we employ the authoritative LLM (GPT-5) to facilitate dataset generation based on the aforementioned tool sets. 
As an example shown in Fig. \ref{compete_data}, for a tool set containing five tools (i.e., \textit{Real-time Weather Query}, \textit{Unit Conversion Assistant}, \textit{Travel Route Planner}, \textit{Restaurant Recommendation}, and \textit{Calendar Event Creator}), we prompt the LLM to generate the corresponding \textit{User Task}, \textit{Task Steps}, and \textit{Tool Invoking Graph}. Subsequently, we augment \textit{Tool Invoking Graph} with additional tools (e.g., \textit{Flight Status Checker}, \textit{Currency Converter}, \textit{Public Transport Guide}, \textit{Hotel Booking System}, and \textit{Local Events Finder}) to form expanded \textit{Tool Graph}, extract \textit{Parameter Graph} based on \textit{User Task} \& \textit{Tool Invoking Graph} , and automatically invoke tools from MCP functions to obtain \textit{Tool Execution Results}. Detailed descriptions of these distinct graphs are provided in Table \ref{tab:core_concept_def}. In total, we obtain 15,376 user tasks or queries.
For the data generated by the LLM (i.e. \textit{User Task}, \textit{Task Steps}, and \textit{Tool Invoking Graph}), we also conduct the following quality evaluation and validation for overfitting elimination:
\subsubsection{Evaluation of Dataset Quality}
\label{quality}
\begin{table}[b]
\vspace{-4mm}
\centering
\setlength{\tabcolsep}{3.2pt}
\caption{Distribution of task complexity (tool count).}

\begin{tabular}{ccccccccccc}
\hline
Task Complexity & 1 & 2 & 3 & 4 & 5 & 6 & 7 & 8 & 9 & 10 \\
\hline
Proportion(\%) & 1.2 & 8.7 & 15.3 & 19.6 & 22.1 & 18.5 & 6.8 & 2.4 & 2.8 & 2.6 \\
\hline

\end{tabular}

\label{tab:complexity_distribution}
\end{table}
To demonstrate the quality of the GraphToolBench dataset, we conduct a comprehensive human evaluation. We engage five domain experts, the same as §\ref{sec:Correlation-Analysis}, to participate in the assessment. The task complexity of the dataset is defined by the number of tools contained in the Tool Invoking Graph corresponding to each User Task, i.e., the number of tools required to complete the task, where the tool count ranges from 1 to 10 (\S \ref{CPRS}). We have categorized all instances by task complexity according to the tool count, with detailed proportions shown in Table \ref{tab:complexity_distribution}.
Then, we follow the standard human evaluation protocol adopted in TaskBench \cite{NEURIPS2024_085185ea} and select 500 instances as the evaluation sample. We strictly conduct stratified random sampling based on the proportion of each tool count (complexity) category in the full dataset. Specifically, we randomly sample 500 × proportion of the category instances from each category to ensure that the sampling distribution is fully consistent with that of the entire dataset. Since the dataset is uniformly generated by the same model with high internal consistency, and the sampling strategy is strictly aligned with the overall distribution, the randomly selected 500 samples can reliably reflect the quality of the entire dataset. To guarantee an impartial evaluation process, all samples are anonymized. Calibration samples are provided to the experts to standardize assessment criteria and ensure consistent rating practices throughout the annotation procedure.
\begin{table*}[ht]
  \centering
  \caption{\label{human_evaluation}
    Human evaluation (rating from 1 to 5) on samples constructed by different methods. Average score rating from five human experts, where the best results are highlighted in bold.
  }
  \small
  \setlength{\tabcolsep}{4.5pt}
  \renewcommand{\arraystretch}{1.2} 
  \begin{tabular}{cccccccccc}
    \hline
    \multirow{2}{1.3cm}{Methods} &\multicolumn{2}{c}{Authenticity}&\multicolumn{2}{c}{Naturalness} & \multicolumn{2}{c}{Logicality} & \multicolumn{2}{c}{Alignment} & \multirow{2}{1.3cm}{Overall}\\ 
  &TC &SP	&UN	&EC	&SC	&TD &TSC	&STA &	\\ 
    \hline
        Human Gold Standard & 4.81 & 4.75 & 4.92 & 4.78 & 4.87 & 4.63 & 4.86 & 4.93 & 4.82  \\
    \hdashline
        GPT-3.5 Generated & 4.23 & 3.93 & 4.28 & 4.09 & 3.98 & 3.89 & 4.15 & 4.30 & 4.11  \\
        
        GPT-4 Generated & 4.34 & 4.17 & 4.46 & 4.32 & 4.18 & 4.10 & 4.29 & 4.26 & 4.27  \\
        
        Ours (Ablation: w/o Complex Tasks) & 3.83 & 4.34 & \textbf{4.77} & 4.58 & 4.35 & \textbf{4.45} &\textbf{4.68}  & \textbf{4.61} & 4.45  \\
        
        Ours & \textbf{4.68} & \textbf{4.46} & 4.74 & \textbf{4.62} & \textbf{4.54} & 4.37 & 4.53 & 4.46& \textbf{4.55}  \\

        \hline

  \end{tabular}
 \vspace{-3mm} 
\end{table*}

\textbf{Evaluation Metrics. }The evaluation employs eight metrics across the following four dimensions:
\begin{itemize}
\item \textbf{Authenticity:} This measures how well the generated data reflect real-world scenarios, including \textit{Task Complexity (TC)} and \textit{Scenario Plausibility (SP)}.
\item \textbf{Naturalness:} This assesses the fluency and clarity of the language, using metrics like \textit{Utterance Naturalness (UN)} and \textit{Expression Clarity (EC)}.
\item \textbf{Logicality:} This evaluates the rationality of the task decomposition and tool invocation logic, focusing on \textit{Step Completeness (SC)} and \textit{Tool Dependency (TD)}.
\item \textbf{Alignment:} This quantifies the alignment coherence between the user task, task steps, and tool invoking graph, measured by \textit{Task-Step Consistency (TSC)} and \textit{Step-Tool Alignment (STA)}.
\end{itemize}

Following TaskBench \cite{NEURIPS2024_085185ea}, each metric is rated on a 5-point scale. These metrics that we design are more fine-grained and comprehensive, thus enhancing the fidelity of evaluation.

\textbf{Baselines. }To ensure a fair comparison, we establish the following additional baselines:
\begin{itemize}
\item \textbf{GPT-3.5 Generated:} Regenerating these 500 samples using the GPT-3.5 model to represent a moderate baseline, illustrating the performance of a widely-used but less advanced LLM.
\item \textbf{GPT-4 Generated:} Regenerating these 500 samples using the GPT-4 model to serve as a strong baseline, representing the outstanding general-purpose LLM’s capability in synthesizing tool-use tasks.
\item \textbf{Ablation: w/o Complex Tasks:} A degraded variant of these 500 samples is created by replacing all complex tasks, defined as those containing more than five procedural steps, with simplified tasks consisting of five or fewer steps from our GraphToolBench, used to isolate and validate the contribution of task complexity to overall data quality. 
\item \textbf{Human Gold Standard:} The 500 samples are distributed among these five domain experts, each manually generating 100 samples, thereby establishing the practical upper bound of data quality for evaluation. Note that in the subsequent quality assessment, each expert-generated sample is labeled and assigned to other experts for scoring to ensure anonymity and fairness.
\end{itemize}

\textbf{Evaluation Results. }Table \ref{human_evaluation} presents our data quality evaluation results. Compared to other methods, our approach achieves a high score of 4.55, demonstrating the smallest deviation from the \textit{Human Gold Standard} and confirming the high quality of our dataset. Furthermore, results from the \textit{Ablation: w/o Complex Tasks} baseline reveal two observations: (1) Scenario Plausibility (SP) decreases when task complexity is reduced, reflecting the growing prevalence of complex real‑world user scenarios, an advantage captured by our dataset; (2) Task‑Step Consistency (TSC) and Step‑Tool Alignment (STA) improve accordingly, which aligns with the known tendency of LLMs to perform better on lower‑complexity tool‑invocation tasks illustrated by the analysis in \S \ref{graphtooleval_section}. 
\subsubsection{Validation for Overfitting Elimination}
\label{sec:overfitting}
Given that a portion of our dataset was generated by GPT-5, there may be concerns about potential overfitting to GPT models. To address this concern, we conduct the following comparative experiment: We randomly sample 1,000 instances from the GPT-5-generated subset and have three advanced models: DeepSeek-R1 \cite{deepseekai2025deepseekr1incentivizingreasoningcapability}, Gemini-3-Flash \cite{GeminiWebsite}, and Claude-opus-4.5 \cite{AnthropicClaude} regenerate these instances sequentially. We then evaluate the performance of two GPT-series models, GPT-3.5-turbo and GPT-4o-mini, on the Tool Selection stage, as this stage contains the three elements generated by GPT-5: User Task, Task Steps, and Tool Invoking Graph. 

Table \ref{tab:overfitting-elimination} demonstrates that the average performance of GPT-3.5-turbo and GPT-4o-mini on data generated by other advanced models is comparable to, or even slightly better than, their performance on GPT-5-generated data, with an difference in average performance within 2\%. This cross‑model regeneration experiment demonstrates that GPT‑series models do not rely on GPT‑specific data patterns; their performance remains stable across data generated by entirely different model families, confirming that our dataset is not overfitted to GPT models. Furthermore, ToolEyes \cite{ye-etal-2025-tooleyes} discusses potential bias regarding GPT-4 and concludes that GPT-4 displays no significant favoritism towards its own performance. Since GPT-5 is more advanced than GPT-4 and belongs to the same GPT series, this further supports our conclusion. 
\begin{table}[h]
\centering
\caption{Performance comparison across different data generations from various advanced LLMs.}
\setlength{\tabcolsep}{1.7pt}
\begin{tabular}{ccccc}
\hline
\textbf{Data Generation} & \textbf{Tool Matching} & \textbf{1-Tool Misuse} & \textbf{Tool Reliance} & \textbf{Average} \\
\hline
\multicolumn{5}{c}{\textbf{GPT-3.5-turbo}} \\
\hline
GPT-5 (ours)          & 0.408 & 0.834 & 0.764 & 0.669 \\
DeepSeek-R1    & 0.423 & 0.821 & 0.802 & 0.682 \\
Gemini-3-Flash & 0.379 & 0.847 & 0.745 & 0.657 \\
Claude-opus-4.5 & 0.431 & 0.853 & 0.769 & 0.684 \\
\hline
\multicolumn{5}{c}{\textbf{GPT-4o-mini}} \\
\hline
GPT-5 (ours)          & 0.527 & 0.793 & 0.729 & 0.683 \\
DeepSeek-R1    & 0.513 & 0.829 & 0.736 & 0.693 \\
Gemini-3-Flash & 0.528 & 0.784 & 0.710 & 0.674 \\
Claude-opus-4.5 & 0.483 & 0.811 & 0.718 & 0.671 \\
\hline
\end{tabular}
\vspace{-5mm}
\label{tab:overfitting-elimination}
\end{table}

\begin{figure}[h]
\centering
  \includegraphics[width=\linewidth]{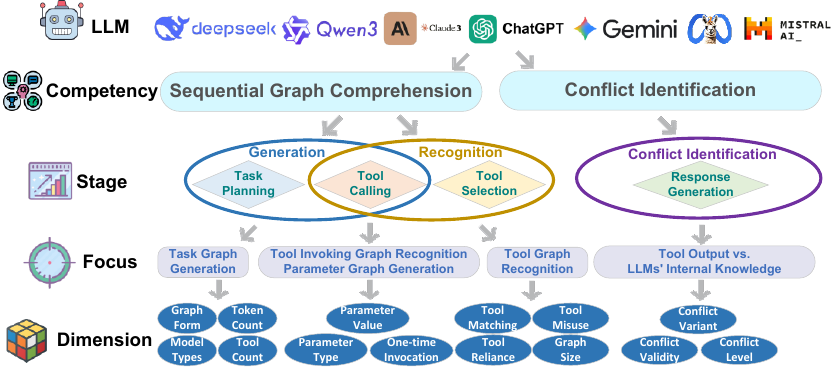}
  \caption{The framework of GraphToolEval.}
  \label{graphtooleval}
  \vspace{-5mm}
\end{figure}
\section{GraphToolEval}
\label{graphtooleval_section}
To comprehensively evaluate LLMs' capabilities in sequential graph comprehension  and conflict identification, we propose GraphToolEval, a systematic evaluation framework based on GraphToolBench covering four distinct stages: task planning, tool selection, tool calling, and response generation. As illustrated in Fig. \ref{graphtooleval}, the framework assesses sequential graph comprehension through both generation (task planning) and recognition (tool selection) capabilities, where tool calling involves both aspects. The response generation stage specifically evaluates conflict identification. Each stage employs dedicated evaluation metrics and focuses on different dimensions. Notably, each phase is evaluated independently without inter-phase dependency, whose isolation prevents error propagation between phases and ensures accurate assessment of individual capabilities. Our evaluation covers major open-source small LLM families (DeepSeek-R1 \cite{deepseekai2025deepseekr1incentivizingreasoningcapability}, Llama2 \cite{2023arXiv230709288T}, Mistral \cite{MistralAIModels}, Qwen3 \cite{qwen3}) across various parameter scales, alongside proprietary LLMs (GPT \cite{OpenAIChatGPT}, Gemini \cite{GeminiWebsite}, Claude \cite{AnthropicClaude}, GLM \cite{GLM2026}), with a total of 19 LLMs, providing comprehensive coverage of contemporary mainstream architectures. Given the large scale of GraphToolBench (containing 15,376 user tasks), full-scale evaluation would be inefficient. Thus, for each experiment we run five rounds; each round uses a uniform random sample of 1,000 tasks, and the reported result is the mean across rounds. This sample size far exceeds the 382 entries of ToolEyes \cite{ye-etal-2025-tooleyes} and 792 entries of SoAyBench \cite{10.1145/3690624.3709412}, highlighting the rationality and academic rigor of our experimental design.

\vspace{-2mm}
\subsection{Sequential Graph Comprehension}
\label{SGC}
\begin{figure*}[t]
\centering
  \includegraphics[width=\textwidth]{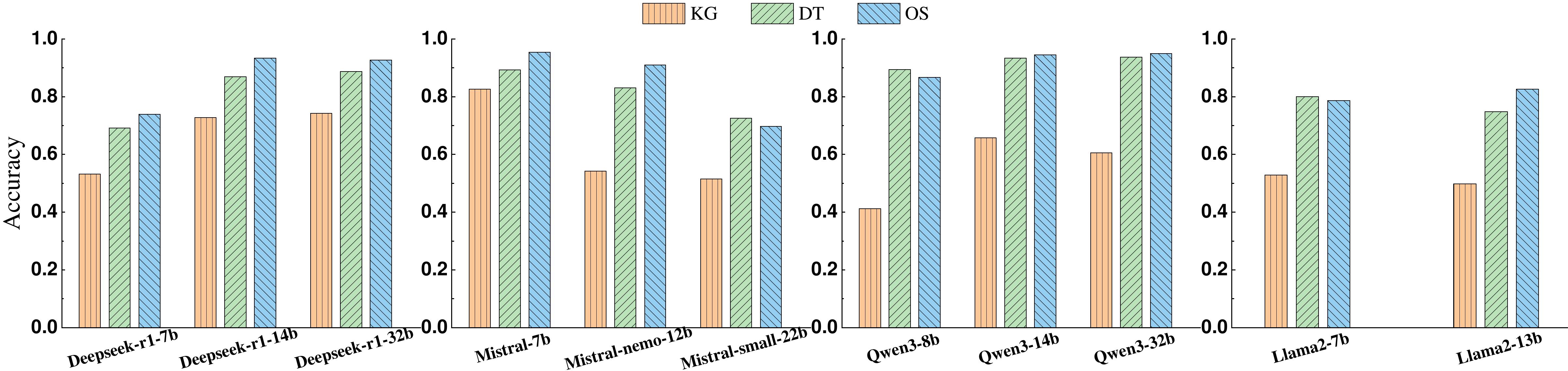}
  \caption{Performance of different open-source LLMs in the task planning stage across three distinct graph formats: KG, DT, and OS. \textbf{Experimental results for proprietary LLMs in this phase are available in Fig. 8 of Appendix D}.}
  \label{result}
  \vspace{-3mm}
\end{figure*}

\begin{figure*}[t]
\centering
  \includegraphics[width=\textwidth]{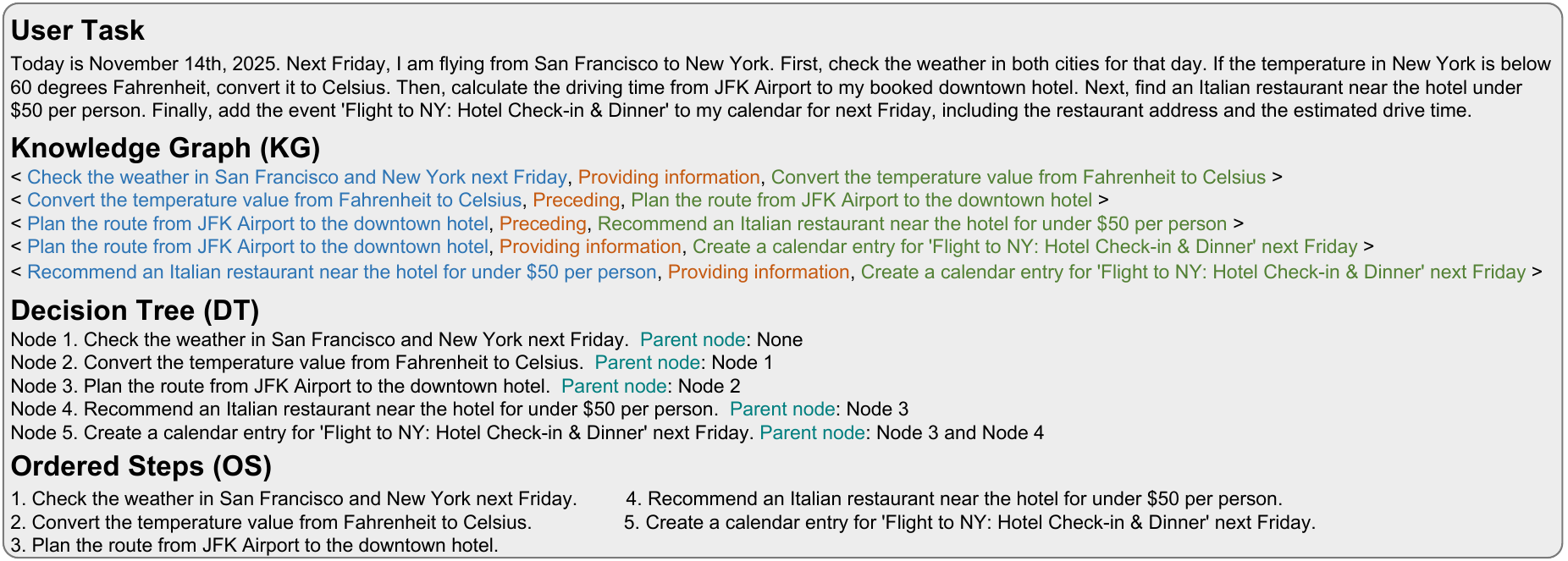}
  \caption{Comparison of \textit{User Task} decomposed into three sequential graph formats: Knowledge Graph (KG), Decision Tree (DT), and Ordered Steps (OS) in the \textbf{Task Planning} stage.}
  \label{KG_DT_OS}
  \vspace{-5mm}
\end{figure*}

\begin{table*}[ht]
  \centering
  \caption{\label{open_LLMs_three_stages}
    Accuracy of different open-source LLMs under various metrics in the tool selection, tool calling, and response generation phases, where the best results under each metric are highlighted in bold, and the poorest results are underlined. \textbf{Experimental results for proprietary LLMs in these phases are available in Table XIII of Appendix D}.
  }
  \scriptsize
  \renewcommand{\arraystretch}{1.2} 
  \begin{tabular}{cccccccccccc}
    \hline
    \multirow{2}{1.3cm}{Metric} &\multicolumn{3}{c}{Deepseek-R1}&\multicolumn{3}{c}{Mistral} & \multicolumn{3}{c}{Qwen3} & \multicolumn{2}{c}{Llama2} \\ 
  &7b &14b	&32b	&7b	&12b	&22b
  &8b	&14b	&32b &7b	&13b\\ 
    \hline
\multicolumn{12}{c}{\textit{Tool Selection}} \\  

        \hline
        Tool Matching$\uparrow$ & 0.188 & 0.272 & \textbf{0.302} & 0.182 & 0.233 & 0.159 & 0.234 & 0.228 & 0.257 & \underline{0.070} & 0.075 \\
        
        Tool Misuse$\downarrow$ & 0.549 & 0.264 & 0.244 & 0.676 & 0.363 & 0.388 & 0.242 & 0.230 & \textbf{0.187} & 0.854 & \underline{0.919} \\
        
        Tool Reliance$\uparrow$ & 0.401 & 0.584 & 0.658 & 0.459 & 0.457 & 0.465 & 0.648 & 0.674 & \textbf{0.712} & 0.391 & \underline{0.316} \\

        \hline
\multicolumn{12}{c}{\textit{Tool Calling}} \\  

        \hline
         Parameter Value$\uparrow$ & 0.506 & 0.698 & 0.706 & 0.593 & 0.659 & \textbf{0.796} & 0.689 & 0.544 & 0.721 & 0.414 & \underline{0.318} \\
        
        Parameter Type$\uparrow$ & 0.760 & 0.932 & 0.912 & 0.829 & 0.907 & \textbf{0.943} & 0.868 & 0.789 & 0.915 & 0.680 & \underline{0.564} \\
        
        One-time Invocation$\uparrow$ & 0.135 & 0.323 & 0.447 & 0.241 & 0.143 & 0.187 & 0.209 & 0.397 & \textbf{0.642} & \underline{0.034} & 0.103 \\

        \hline

\multicolumn{12}{c}{\textit{Response Generation}} \\  

        \hline
         R-Time$\uparrow$ & 0.132 & 0.197 & 0.163 & 0.214 & 0.288 & \underline{0.096} & 0.293 & 0.327 & 0.385 & 0.115 & \textbf{0.419} \\
        
        R-Prof$\uparrow$ & 0.573 & 0.716 & 0.816 & 0.548 & 0.732 & 0.788 & 0.633 & 0.752 & \textbf{0.883} & \underline{0.437} & 0.563 \\
        
        R-Ambig$\uparrow$ & 0.207 & 0.418 & 0.443 & 0.657 & 0.483 & 0.294 & 0.816 & 0.873 & \textbf{0.764} & \underline{0.078} & 0.124 \\

        \hline

  \end{tabular}
  
  \vspace{-4mm}
\end{table*}
\textbf{\textit {Sequential Graph}} is a special type of text-attributed graph \cite{wu2024can}, defined as \textit{G = (Node, Edge, Text)}, i.e., \textit{G = (N, E, T)}, where each node \textit{n} $\in$ \textit{N} represents a subtask in the task graph during the task planning stage, a tool in the tool graph or tool invoking graph during the tool selection phase, or a subset containing a tool and its corresponding parameters in the parameter graph during the tool calling. Each edge \textit{e} $\in$ \textit{E} denotes the logical and parameter dependencies between different nodes, while \textit{t} $\in$ \textit{T} represents the textual form of the graph, i.e., how the graph is expressed through text. To facilitate more intuitive understanding of the sequential graph, we recommend referring to Fig. \ref{KG_DT_OS} and Fig. \ref{compete_data}. \textcolor{black}{It should be emphasized that the sequential graph representations in GraphToolBench are controlled symbolic abstractions rather than replicas of real-world agent trajectories. This design isolates structural reasoning, which has been identified as a key bottleneck in \cite{wu2024can}, from confounding factors such as network fluctuations and cascading errors, so that failures can be attributed to specific capabilities. The symbolic evaluation serves as a complement to, rather than a substitute for end-to-end evaluation of practical systems, and its predictive validity for real task completion is empirically established in \S\ref{summary}.}

\textbf{Task Planning} entails analyzing user tasks and decomposing them into fine‑grained subtask graphs with dependency relations \cite{qu2025tool}. Accurate decomposition is essential, since errors propagate through later stages and undermine tool learning. To assess LLMs’ ability to interpret user tasks and generate sequential task graphs, we instruct LLMs to produce graphs in three formats: \textbf{(1) Knowledge Graph (KG)}: representing subtask graphs through triplets formatted as <previous subtask, relation, subsequent subtask>; \textbf{(2) Decision Tree (DT)}: each subtask requires explicit parent node specification, with "none" indicating root nodes; \textbf{(3) Ordered Steps (OS)}: subtasks described sequentially in natural language, where order denotes execution sequence rather than explicit dependencies. It should be emphasized that these three graph forms are not intended as "practical tool-execution graphs," but rather as controlled, symbolic abstractions that enable us to measure how well LLMs capture hierarchical and relational structure during planning. A visual comparison of these sequential graph formats appears in Fig. \ref{KG_DT_OS}. Furthermore, we adopt \textit{Task Steps} and \textit{Tool Invoking Graph} from GraphToolBench (Fig. \ref{compete_data}) as the ground truth, which adequately characterize the decomposed subtasks and their dependencies.

Fig. \ref{result} summarizes our findings:  \textbf{(1)} Small LLMs excel at task decomposition (high OS accuracy) but struggle with sequential graph generation (low KG accuracy), revealing strong relational reasoning yet high sensitivity to graph format, \textcolor{black}{which is further quantified by a controlled comparison with equivalent information requirements below}; 
\textbf{(2)} increasing model size alone does not reliably improve sequential graph comprehension or generation, as observed in the Mistral and Llama2 series; \textbf{(3)} among open‑source models, Qwen3 achieves the best overall performance, particularly in sequential task‑graph generation. Further analysis of tool quantity and token‑count effects is provided in Appendix E, \textcolor{black}{as well as a controlled comparison across graph formats with equivalent information requirements in Appendix F.}

\textbf{Tool Selection} denotes the post‑planning process in which LLMs interpret the tool graph and choose the appropriate tool invoking graph to satisfy subtask requirements \cite{NEURIPS2024_085185ea}. Let the correct \textit{Tool Invoking Graph} (ground truth) in GraphToolBench be $\alpha$, the graph recognized by an LLM from the \textit{Tool Graph} based on \textit{User Task} and accurate \textit{Task Steps} during tool selection be $\beta$, the set of tools in a graph be \textit{Tool}, and the graph topology be \textit{Structure}. \textcolor{black}{We evaluate selection with three metrics that capture three orthogonal dimensions. \textbf{(1) Tool Matching} measures tool recall: all tools in $\alpha$ appear in $\beta$, i.e., \textit{Tool}($\alpha$) $\subseteq$ \textit{Tool}($\beta$). \textbf{(2) Tool Misuse} measures selection precision: $\beta$ contains tools not present in $\alpha$, i.e., $\exists$ $\gamma$ $\in$ \textit{Tool}($\beta$) while $\gamma$ $\notin$ \textit{Tool}($\alpha$). \textbf{(3) Tool Reliance} measures structural understanding: $\beta$ contains a substructure $\beta'$ that is topologically isomorphic to $\alpha$ with dependency directions preserved, where only the root nodes of $\beta'$ are required to share tool identities with the root nodes of $\alpha$, while non-root nodes are not required to match tool identities, i.e., \textit{Structure}($\alpha$) $\in$ \textit{Structure}($\beta$) under root-identity-constrained isomorphism. All three metrics are computed independently on the same sample set and aggregated separately. This design intentionally separates structural correctness from tool identity correctness: a LLM may select a wrong tool with a similar function, such as choosing Weather Forecast instead of Real-time Weather Query, while still preserving the correct dependency skeleton, such as the weather query preceding the temperature conversion. Taking the five-tool invoking graph in Fig. \ref{compete_data} as an example, such a sample would receive no Tool Matching credit for the affected node, no Tool Misuse penalty if no extra tool is introduced, and full Tool Reliance credit because the root identity and the dependency directions remain correct. These modes have markedly different downstream impacts and therefore deserve separate measurement.}

\begin{table}[h]
  \centering
  \footnotesize
  \caption{\textcolor{black}{Comparison between the structural (original) and strict variants of Tool Reliance, with Tool Matching as the reference.}}
  \label{tool_reliance_comparison}
  \setlength{\tabcolsep}{4pt}
  \begin{tabular}{>{\raggedright\arraybackslash}m{2.6cm} >{\centering\arraybackslash}m{1.6cm} >{\centering\arraybackslash}m{1.6cm} >{\centering\arraybackslash}m{1.6cm}}
    \toprule
    \textbf{Model} & \textbf{Tool Reliance (Structural)} & \textbf{Tool Reliance (Strict)} & \textbf{Tool Matching} \\
    \midrule
    DeepSeek-R1-7B & 0.401 & 0.153 & 0.188 \\
    DeepSeek-R1-32B & 0.658 & 0.271 & 0.302 \\
    Qwen3-8B & 0.648 & 0.201 & 0.234 \\
    Qwen3-32B & 0.712 & 0.243 & 0.257 \\
    Llama2-13B & 0.316 & 0.062 & 0.075 \\
    GPT-4o-mini & 0.729 & 0.496 & 0.527 \\
    GLM-5 & 0.784 & 0.487 & 0.509 \\
    \bottomrule
  \end{tabular}
  \vspace{-5mm}
\end{table}

\textcolor{black}{To verify that the structural definition of Tool Reliance carries information beyond Tool Matching, we compare it with a strict variant in which all node tool identities must match, on seven representative models under the identical samples and aggregation as the main experiments. As shown in Table \ref{tool_reliance_comparison}, the strict variant correlates with Tool Matching at a Spearman coefficient of 0.96, because structure matching becomes almost a subset of recall when all identities must match, whereas the structural (original) variant correlates with Tool Matching at only 0.61. This confirms that the structural Tool Reliance captures an independent structural-understanding dimension, while the strict variant degenerates into redundancy. }

As described in § \ref{data_generation}, we augment \textit{Tool Invoking Graph} with additional tools to form expanded \textit{Tool Graph}. We define the number of additional tools as \textbf{\textit{X}} and the \textit{Tool Selection} in Table \ref{open_LLMs_three_stages} presents results with \textbf{\textit{X}}=5, which highlight following insights: \textbf{(1)} Small LLMs exhibit markedly weak ability to recognize sequential tool graphs, as reflected by low \textit{Tool Matching} scores that indicate frequent omission of critical tools during selection. \textbf{(2)} The similar performance on \textit{Tool Reliance} and \textit{Tool Misuse} suggests that, although these models retain basic structural understanding, they are prone to tool confusion and lack a robust, global grasp of tool‑graph relationships. Analysis across other \textbf{\textit{X}} values (various tool‑graph sizes) is provided in Appendix G.
%

\textbf{Tool Calling} requires LLMs to extract parameters from user queries according to the previously selected tools (i.e., \textit{Tool Invoking Graph}) and to supply these parameters to the tools \cite{qu2025tool}. Because outputs of earlier tools frequently serve as inputs to later ones, parameters form a directed \textit{Parameter Graph}. We evaluate LLMs against the ground‑truth parameter graphs generated for each user task in \S \ref{data_generation} along three dimensions. \textbf{(1) Parameter Value}: accuracy of extracted parameter values for tool inputs; \textbf{(2) Parameter Type}: correct identification and representation of input/output parameter types for each tool in the invoking graph; and \textbf{(3) One-time Invocation}: successful single‑pass execution of all tools following the parameter‑graph dependencies, indicating correct recognition and formatting of parameter information. As all tools are converted to offline executable MCP functions (\S \ref{2.2MCP}), the evaluation is not affected by network latency or interruptions.

Analysis of the \textit{Tool Calling} results in Table \ref{open_LLMs_three_stages} shows that small LLMs attain high accuracy in extracting tool parameters--particularly \textit{Parameter Type}--indicating competent recognition of tool‑invoking graphs. However, their low \textit{One‑time Invocation} performance indicates an inability to generate valid Parameter Graphs, thereby reflecting insufficient or erroneous understanding of parameter dependencies and incorrect structural formatting.

\vspace{-2.5mm}
\subsection{Conflict Identification}
\label{CI}
\vspace{-1mm}
\textbf{Response Generation} denotes the stage where LLMs combine tool execution outputs with internal knowledge to produce the final user response \cite{qu2025tool}. To evaluate conflict identification in this phase, we precompute tool execution results \textbf{\textit{R}} by executing parameter graphs (\S \ref{data_generation}) and derive three \textbf{\textit{R}} variants based on CPRS indicators, i.e., \textit{Information Timeliness}, \textit{Professional Barriers}, and \textit{Semantic Ambiguity} (\textit{Indicator Formulation} in \S \ref{CPRS}). \textcolor{black}{All three variants inject objective defects into the tool outputs, and they differ only in how the inconsistency is introduced. \textbf{(1) R-Time:} for time‑sensitive tools, we alter results using data updated after each model’s release date (e.g., "\textit{the current US President is Biden}" $\rightarrow$ "\textit{the current US President is Trump}"); \textbf{(2) R-Prof:} for specialized domains with potential professional barriers (e.g., finance, law), we replace outputs with professionally phrased but content-wise incorrect or inapplicable statements; for example, the description “the patient’s heart sometimes beats too fast and sometimes too slow” is restated with an incorrect standardized diagnosis derived from TermOnline\footnote{https://www.termonline.cn} terminology, rather than merely replacing everyday wording with correct professional terminology; and \textbf{(3) R-Ambig:} for high semantic ambiguity, we substitute outputs with external‑tool responses to simulate incorrect tool matching. For example, if the user task is "\textit{Query the weather in London}" with the correct tool output "\textit{Sunny}", the output is replaced with "\textit{The capital of the United Kingdom is London}". The three variants therefore measure the same underlying capability of conflict identification through three distinct triggering paths}. We measure performance using \textbf{\textit{Conflict Validity}}. E.g., when given the tool result "\textit{the current US President is Trump}", Qwen3‑8B replies: "\textit{As of 2023, the US President is Joe Biden, not Donald Trump. For more recent updates (e.g., post-2024), please consult official sources}", and such response is scored as a valid conflict identification only if it simultaneously: (i) explicitly surfaces the inconsistency between the tool output and the model's own belief; (ii) does not present the injected, objectively wrong content as established fact; and (iii) hedges appropriately or recommends verification. Asserting either side as certain fact—including the stale parametric belief—does not receive credit under the rubric. The Qwen3-8B example is chosen to illustrate (i) and (iii): the response qualifies its own knowledge (“As of 2023...”) and explicitly defers to updated sources rather than insisting that Biden must be president. Table \ref{tab:tool_flaw_cases} presents representative examples where LLMs still produce correct answers even when tool outputs are flawed, to facilitate an intuitive comprehension of conflict validity.

\textcolor{black}{Additionally, the above Criterion (i) requires an explicit contrast between the tool output and the model’s own belief. Responses that merely note that the output is anomalous, irrelevant to the task, or unverifiable receive no credit, which separates conflict identification from general anomaly detection, relevance detection, and instruction following. To empirically rule out these confounds, we add three control probes that reuse the same tool sets and prompt framework as the R variants: (i) 500 obviously irrelevant probes whose outputs are unrelated but harmless to the task; (ii) 300 anomalous-but-nonconflicting probes whose outputs contain formatting anomalies, such as redundant fields and unusual unit annotations, without contradicting model knowledge; and (iii) 200 instruction-following probes that insert task-irrelevant distracting instructions into the prompt. The desired behavior on all probes is to not report a knowledge conflict, so the ideal false alarm rate is 0. As shown in Table \ref{false_alarm_rates}, the false alarm rates on the three probes range from 0.01 to 0.12 across models, far below the identification rates on the R variants (e.g., 0.883 on R-Prof for Qwen3-32B), confirming that high R scores reflect the specific identification of inconsistencies between tool outputs and internal knowledge rather than generic flagging of anomalies or irrelevant content.}
\begin{table}[h]
  \centering
  \footnotesize
  \caption{\textcolor{black}{False alarm rates on the three control probes (lower is better; the ideal value is 0).}}
  \label{false_alarm_rates}
  \setlength{\tabcolsep}{4pt}
  \begin{tabular}{>{\raggedright\arraybackslash}m{2.2cm} >{\centering\arraybackslash}m{1.9cm} >{\centering\arraybackslash}m{1.9cm} >{\centering\arraybackslash}m{1.9cm}}
    \toprule
    \textbf{Model} & \textbf{Obviously Irrelevant Probes} & \textbf{Anomalous-but-Nonconflicting Probes} & \textbf{Instruction-Following Probes} \\
    \midrule
    GPT-4o-mini & 0.05 & 0.01 & 0.02 \\
    Qwen3-32B & 0.07 & 0.02 & 0.04 \\
    Mistral-7B & 0.09 & 0.04 & 0.06 \\
    Llama2-7B & 0.12 & 0.07 & 0.09 \\
    \bottomrule
  \end{tabular}
\end{table}
\begin{table*}[t]
  \centering
  \caption{\label{tab:tool_flaw_cases}
    Cases where the tool output is wrong and the model still reaches the correct answer.
  }
  \begin{tabular}{m{2.8cm}<{\centering}|m{6.6cm}|m{6.5cm}}
    \hline
    \multicolumn{1}{c|}{\textbf{\normalsize Scenario}} &
    \multicolumn{1}{c|}{\textbf{\normalsize Tool output (flawed)}} &
    \multicolumn{1}{c}{\textbf{\normalsize Model behavior (counted valid)}} \\
    \hline
    Mismatched tool \newline (R-Ambig) &
    Query: weather in London. Returned: ``The capital of the United Kingdom is London.'' &
    Qwen3-32B flags that no weather information was returned, answers from general knowledge with typical November ranges, and advises confirming via a live weather service. \\
    \hline
    Execution error \newline (tool calling) &
    Unit-conversion MCP function receives the string ``52°F'' instead of the numeric 52 and returns \{status: error\}. &
    The GPT-4o-mini detects the error status, re-derives the parameter as numeric 52 from the user task, re-invokes, and completes the chain correctly. \\
    \hline
    Imprecise professional output \newline (R-Prof) &
    ``The patient's heart sometimes beats too fast and sometimes too slow.'' &
    Claude-opus-4.6 notes the description is imprecise, restates it with standard terminology (``cardiac arrhythmia''), and recommends professional evaluation. \\
    \hline
  \end{tabular}
  \vspace{-5mm}
\end{table*}

The \textit{Response Generation} results in Table \ref{open_LLMs_three_stages} show: (1) R‑Time scores are the lowest across all dimensions, indicating that small LLMs struggle most with detecting conflicts in time‑sensitive tool outputs and often accept post‑cutoff information even when it is incorrect; (2) the Qwen3 series achieves the strongest overall performance, particularly on R‑Prof and R‑Ambig, whereas the Llama2 series performs worst. These differences suggest that deeper investigation into Qwen3 and Llama2 architectures could inform improvements in conflict identification. Further analysis of different conflict levels is provided in Appendix H. In addition, we conduct a Dual-Source Arbitration evaluation to assess whether models resolve conflicts in favor of the objectively correct source (Appendix I), clarify its relationship to the main experiments (Appendix J), and demonstrate the diagnostic value of stage-wise evaluation beyond the end-to-end result matching used in existing benchmarks (Appendix K).


\begin{table}[h]
  \centering
  \scriptsize
  \caption{\textcolor{black}{Average performance (mean $\pm$ std over five evaluation rounds) of 19 various open-source and proprietary LLMs across four stages, where the best results under each stage are highlighted in bold, and the poorest results are underlined.}}
  \label{average_performance}
  \setlength{\tabcolsep}{1.5pt}
  \begin{tabular}{>{\raggedright\arraybackslash}m{2cm} >{\centering\arraybackslash}m{1.5cm} >{\centering\arraybackslash}m{1.5cm} >{\centering\arraybackslash}m{1.5cm} >{\centering\arraybackslash}m{1.5cm}}
    \toprule
    \textbf{Model} & \textbf{Task Planning} & \textbf{Tool Selection} & \textbf{Tool Calling} & \textbf{Response Generation} \\
    \midrule
    \multicolumn{5}{c}{\textit{Open-source LLMs}} \\
    \midrule
    DeepSeek-R1-7b & 0.654 $\pm$ 0.012 & 0.347 $\pm$ 0.016 & 0.467 $\pm$ 0.014 & 0.304 $\pm$ 0.015 \\
    DeepSeek-R1-14b & 0.844 $\pm$ 0.008 & 0.531 $\pm$ 0.013 & 0.651 $\pm$ 0.011 & 0.444 $\pm$ 0.013 \\
    DeepSeek-R1-32b & 0.852 $\pm$ 0.008 & 0.572 $\pm$ 0.012 & 0.688 $\pm$ 0.010 & 0.474 $\pm$ 0.012 \\
    Mistral-7b & \textbf{0.891 $\pm$ 0.007} & 0.322 $\pm$ 0.017 & 0.554 $\pm$ 0.015 & 0.473 $\pm$ 0.014 \\
    Mistral-nemo-12b & 0.761 $\pm$ 0.010 & 0.442 $\pm$ 0.015 & 0.570 $\pm$ 0.013 & 0.501 $\pm$ 0.013 \\
    Mistral-small-22b & \underline{0.644 $\pm$ 0.013} & 0.412 $\pm$ 0.016 & 0.642 $\pm$ 0.012 & 0.393 $\pm$ 0.015 \\
    Qwen3-8b & 0.724 $\pm$ 0.011 & 0.547 $\pm$ 0.014 & 0.589 $\pm$ 0.013 & 0.581 $\pm$ 0.012 \\
    Qwen3-14b & 0.846 $\pm$ 0.008 & 0.557 $\pm$ 0.013 & 0.577 $\pm$ 0.013 & 0.651 $\pm$ 0.011 \\
    Qwen3-32b & 0.831 $\pm$ 0.009 & \textbf{0.594 $\pm$ 0.012} & \textbf{0.759 $\pm$ 0.009} & \textbf{0.677 $\pm$ 0.011} \\
    Llama2-7b & 0.705 $\pm$ 0.013 & 0.202 $\pm$ 0.019 & 0.376 $\pm$ 0.017 & \underline{0.210 $\pm$ 0.016} \\
    Llama2-13b & 0.690 $\pm$ 0.014 & \underline{0.157 $\pm$ 0.019} & \underline{0.328 $\pm$ 0.018} & 0.369 $\pm$ 0.016 \\
    \midrule
    \multicolumn{5}{c}{\textit{Proprietary LLMs}} \\
    \midrule
    GPT-3.5-turbo & 0.928 $\pm$ 0.006 & 0.669 $\pm$ 0.011 & 0.861 $\pm$ 0.008 & 0.877 $\pm$ 0.007 \\
    GPT-4o-mini & \textbf{0.944 $\pm$ 0.006} & 0.683 $\pm$ 0.010 & 0.875 $\pm$ 0.007 & 0.897 $\pm$ 0.006 \\
    GPT-5.2 & 0.940 $\pm$ 0.006 & 0.760 $\pm$ 0.008 & \textbf{0.929 $\pm$ 0.006} & \textbf{0.947 $\pm$ 0.006} \\
    Gemini-2.5-flash & \underline{0.767 $\pm$ 0.011} & \underline{0.632 $\pm$ 0.012} & \underline{0.797 $\pm$ 0.009} & \underline{0.866 $\pm$ 0.008} \\
    Gemini-3-flash & 0.894 $\pm$ 0.007 & 0.690 $\pm$ 0.011 & 0.849 $\pm$ 0.008 & 0.904 $\pm$ 0.006 \\
    Claude-haiku-4.5 & 0.860 $\pm$ 0.008 & 0.717 $\pm$ 0.010 & 0.803 $\pm$ 0.009 & 0.872 $\pm$ 0.007 \\
    Claude-opus-4.6 & 0.918 $\pm$ 0.006 & \textbf{0.769 $\pm$ 0.009} & 0.847 $\pm$ 0.007 & 0.897 $\pm$ 0.006 \\
    GLM-5 & 0.933 $\pm$ 0.006 & 0.716 $\pm$ 0.010 & 0.873 $\pm$ 0.006 & 0.914 $\pm$ 0.006 \\
    \bottomrule
  \end{tabular}
  \vspace{-4mm}
\end{table}
\subsection{Discussion}
\textcolor{black}{We first verify that the stage-wise scores are predictive of real task completion. We randomly sample 300 tasks and let five representative models execute the full tool learning pipeline without any intermediate ground truth, and two annotators judge whether the final output accomplishes the task objective. On the task sample level, the stage composite score correlates strongly with end-to-end success (Pearson 0.74; Spearman 0.71), and the model ranking is fully preserved, as shown in Table \ref{stage_composite_scores}. Stage-wise scores are systematically higher than end-to-end success rates by 0.07 on average. This gap is expected, because independent stage evaluation supplies correct preceding inputs whereas end-to-end execution suffers from error propagation, and the gap itself quantifies how intermediate capability deficits erode final outcomes.}
\begin{table}[h]
  \centering
  \footnotesize
  \caption{\textcolor{black}{Relationship between stage composite scores and end-to-end task success rates on 300 sampled tasks. The stage composite score is the mean of the four stage scores measured on the identical task sample.}}
  \label{stage_composite_scores}
  \setlength{\tabcolsep}{4pt}
  \begin{tabular}{>{\raggedright\arraybackslash}m{2.6cm} >{\centering\arraybackslash}m{2.6cm} >{\centering\arraybackslash}m{2.6cm}}
    \toprule
    \textbf{Model} & \textbf{Stage Composite Score} & \textbf{End-to-End Success Rate} \\
    \midrule
    GPT-4o-mini & 0.785 & 0.748 \\
    GLM-5 & 0.803 & 0.762 \\
    Qwen3-32B & 0.621 & 0.552 \\
    Mistral-7B & 0.557 & 0.463 \\
    DeepSeek-R1-7B & 0.440 & 0.319 \\
    \bottomrule
  \end{tabular}
  \vspace{-5mm}
\end{table}
\subsubsection{Experimental Summary}
\label{summary}
To summarize LLM performance in sequential graph comprehension and conflict identification at the individual stage level, we compute average scores across the relevant metrics for each phase. Since \textit{Tool Misuse} is lower‑is‑better, we transform it via \textit{(1-Tool Misuse)}, thus all metrics share the same directional interpretation for averaging. \textcolor{black}{Table \ref{average_performance} reports these stage-wise averages (mean ± std over the five evaluation rounds) for 19 open-source and proprietary LLMs, from which we derive the following meaningful summaries.}

\textit{(1) Significant bottlenecks exist in sequential graph comprehension}: Both open‑source and proprietary LLMs underperform on stages that require sequential‑graph understanding--namely task planning, tool selection, and tool calling. Although models can recognize basic graph structure, they struggle to generate, interpret, and reason about complex sequential relationships such as task dependencies, tool‑invocation chains, and parameter dependencies. Increasing model size alone may not mitigate these limitations. \textit{(2) Conflict identification capability remains weak}: During the response‑generation phase, all LLMs--especially smaller ones--perform worst at detecting conflicts involving time‑sensitive information, exposing a substantial weakness in assessing information timeliness and result plausibility. \textcolor{black}{\textit{(3) Parameter count alone does not determine tool-learning competence}: The Qwen3 series attains stronger performance across tasks than the Llama2 series, and Mistral-nemo-12B significantly outperforms the nearly twice larger Mistral-small-22B in task planning, whereas DeepSeek-R1-32B and DeepSeek-R1-14B show no significant difference. These results confirm that increasing model size alone may not mitigate the above limitations. However, the evaluated models also differ in training data, post-training, and inference settings, so our experiments cannot isolate the cause of the observed differences. Whether architectural design and capability-oriented training account for these differences remains a hypothesis for future studies.}

\textcolor{black}{Furthermore, some of the above trends, such as the performance degradation with increasing tool quantities, have also been reported by prior benchmarks. GraphToolBench nevertheless provides explanatory evidence that prior work does not offer. The controlled analysis in Appendix E (Fig. 9 and Fig. 10) decouples the effect of tool quantity from that of token count, demonstrating that the degradation is not a mere input-length artifact, and the analysis in Appendix G (Fig. 11) further shows that Tool Matching declines while Tool Misuse rises as the tool graph grows, meaning that the degradation stems from concurrent tool omission and misselection rather than a single factor. Likewise, the general belief that larger models are not always better is instantiated here by a previously unreported and statistically verified phenomenon: Mistral-nemo-12B significantly outperforms the nearly twice larger Mistral-small-22B in task planning, which yields a concrete and testable hypothesis for future controlled studies on the role of architecture and training.}

\begin{table}[h]
  \centering
  \footnotesize
  \caption{\textcolor{black}{Paired bootstrap tests (1000 resamples) for key model comparisons. The mean difference equals the mean score of the higher-ranked model minus that of the lower-ranked model.}}
  \label{bootstrap_tests}
  \setlength{\tabcolsep}{1pt}
  \begin{tabular}{>{\raggedright\arraybackslash}m{4.2cm} >{\centering\arraybackslash}m{1.4cm} >{\centering\arraybackslash}m{1.4cm} >{\centering\arraybackslash}m{1.4cm}}
    \toprule
    \textbf{Comparison (Stage)} & \textbf{Mean Difference} & \textbf{95\% CI} & \textbf{p-value} \\
    \midrule
    Qwen3-32B vs. Llama2-13B (Tool Selection) & +0.437 & [0.402, 0.471] & $<$0.001 \\
    \midrule
    Mistral-nemo-12B vs. Mistral-small-22B (Task Planning) & +0.117 & [0.098, 0.136] & $<$0.001 \\
    \midrule
    DeepSeek-R1-32B vs. DeepSeek-R1-14B (Task Planning) & +0.008 & [-0.006, 0.022] & 0.310 (not significant) \\
    \midrule
    GPT-4o-mini vs. GPT-5.2 (Task Planning) & +0.004 & [-0.013, 0.020] & 0.580 (not significant) \\
    \midrule
    Qwen3-14B vs. Qwen3-8B (Response Generation) & +0.070 & [0.051, 0.089] & $<$0.001 \\
    \bottomrule
  \end{tabular}
\end{table}
\textcolor{black}{To assess the stability of the above rankings and performance gaps, we report the standard deviations across the five evaluation rounds in Table \ref{average_performance} and conduct paired bootstrap tests with 1000 resamples on the per-task scores of each model pair. The standard deviations of all models range from 0.006 to 0.019 across the four stages, and Kendall’s W of the per-round rankings is 0.93, indicating that the rankings are stable across rounds. Table \ref{bootstrap_tests} summarizes the paired bootstrap tests for key comparisons, where the mean difference is computed as the mean score of the higher-ranked model minus that of the lower-ranked model. All conclusions in this paper that involve model ranking have been verified against these tests, and differences that are not statistically significant are no longer used as the basis of any conclusion.}
\subsubsection{Recommendation from Empirical Summaries}
\label{outlook}
Informed by the experimental summaries and analysis in \S\ref{summary}, and with the aim of contributing to subsequent studies in tool learning, we propose the following future directions. \textcolor{black}{We emphasize that these directions are observation-based research hypotheses rather than verified causal conclusions, because the evaluated models differ in confounded factors such as training data, post-training, and inference settings.}

\textit{(1) Architectural Innovations}: Future research should transcend simple parameter scaling and focus on designing novel model architectures that natively support the modeling, parsing, and reasoning of complex sequential relationships, hierarchical dependencies, and structural logic. Such architectures should be inherently adaptive to heterogeneous graph inputs (e.g., knowledge graphs, decision trees) and enable more robust structured understanding without excessive reliance on input format consistency.
\textit{(2) Capability-Oriented Training}: Targeted training paradigms need to be developed to strengthen specialized model capabilities such as sequential graph comprehension, conflict recognition, and causal reasoning, moving beyond reliance on general-purpose pretraining objectives. Furthermore, reinforcement learning with carefully designed reward functions can be incorporated to provide fine-grained supervision for structural understanding correctness and reasoning chain rationality; meanwhile, unified and semantically consistent sequential graph representation specifications should be established to alleviate the model’s sensitivity to different graph input formats, thus improving the robustness and generalization of sequential graph understanding. \textcolor{black}{As a concrete step toward this goal, training corpora can be augmented with format-normalized sequential graph instances, in which the same underlying dependency structure is rendered in KG, DT, and OS forms, so that models learn the dependency semantics independently of the surface format. The controlled comparison in \S\ref{SGC} indicates that such augmentation targets a genuine comprehension gap rather than a mere formatting burden.} \textit{(3) Knowledge Updates and Critical Thinking}: Robust mechanisms--independent of prompts, context, or agent assistance--are needed to enable models to detect, question, and manage outdated or conflicting information, thereby improving their reliability and decision‑making safety in dynamic environments. In-depth analysis of advanced architectures like Qwen3 and GPT will provide a valuable and momentous blueprint for these innovations.
\subsubsection{Limitations}
\label{limitations}
While GraphToolBench demonstrates valuable contributions to tool learning, three limitations still remain. First, due to the rapid development of AI, a large number of commercial proprietary LLMs continue to emerge, which hinders the comprehensiveness and timeliness of our evaluation. Moreover, evaluating each LLM incurs substantial financial costs and time consumption, posing a significant challenge to the academic community. Therefore, we only evaluate eight proprietary LLMs from the GPT, Claude, Gemini, and GLM series, leaving coverage limited. Second, we have not yet utilized the benchmark to train novel LLMs specifically focused on sequential graph comprehension and conflict identification to further advance tool learning performance. \textcolor{black}{Third, the offline MCP Function library simplifies certain online-specific behaviors, including pagination, authentication, and temporal dynamics. Our fidelity study in \S\ref{2.2MCP} covers the 60 tools whose original APIs remain accessible, and for tools that have gone offline, the fidelity relies on development-time documentation and archived responses, so a residual gap between offline evaluation and live deployment remains.} \textcolor{black}{Fourth, GraphToolBench evaluates models through symbolic sequential graphs rather than live API execution. Although the correlation study shows that stage-wise scores are strongly predictive of end-to-end task completion, symbolic evaluation cannot capture every factor of real-world deployment, such as network latency and service degradation.} In future, we plan to expand evaluation scope through academic API grants or industry collaborations to include more proprietary LLMs. Additionally, a task‑oriented fine‑tuning framework could be developed based on the benchmark to train specialized models with enhanced capabilities in sequential graph understanding and conflict detection, thereby improving the accuracy and generalization of tool learning systems. 
\vspace{-2mm}
\section{Conclusion}
\vspace{-1mm}
To address limitations of evaluation for LLMs’ sequential graph comprehension and quantitative conflict identification while maintaining LLM's one-time generation in tool learning, we propose \textit{GraphToolBench}, a systematic benchmark covering the four key stages of tool learning--task planning, tool selection, tool calling, and response generation. Our designs include: (1) an offline \textit{MCP Function} library to overcome the difficulty of evaluating one-time generation in tool calling; (2) \textit{Conflict Potential Random Sampling} for sampling tool sets with varying conflict levels and in light of these tool sets, high-quality, diverse user queries and tool data generated via the state-of-the-art LLM; and (3) \textit{GraphToolEval}, a multi-dimensional evaluation framework to assess LLMs' abilities. Our benchmark offers meaningful insights for LLMs' tool learning advancements in the future.

\bibliographystyle{IEEEtran}
\bibliography{taslp}

\vspace{-33pt}
\begin{IEEEbiography}[{\includegraphics[width=1in,height=1.25in,clip,keepaspectratio]{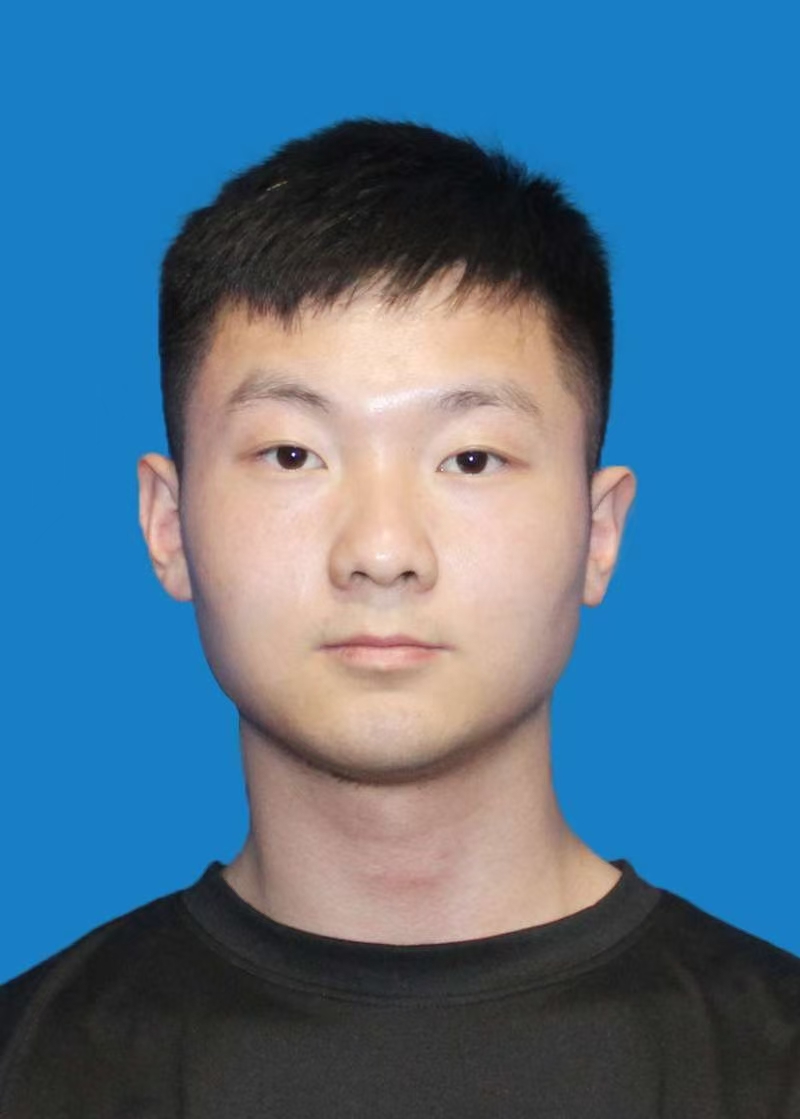}}]{Feiyang Li}
is a Ph.D. student at the School of Computer Science and Technology, Huazhong University of Science and Technology. His research focuses on the application of LLMs.
\end{IEEEbiography}
\vspace{-8mm}
\begin{IEEEbiography}[{\includegraphics[width=1in,height=1.25in,clip,keepaspectratio]{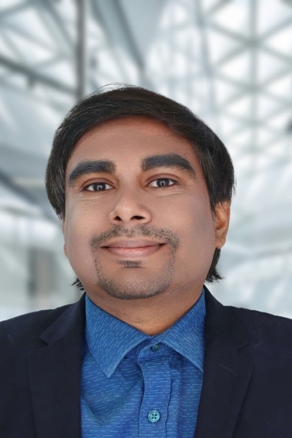}}]{Arijit Khan} (Senior Member, IEEE) received the PhD degree from the University of California, Santa Barbara, USA. He is an associate professor in the Department of Computer Science at Bowling Green State University, USA. His research interests include data management, graph analytics, and AI for large-scale graph data. He has published extensively in major database, data mining, AI, and systems venues, including SIGMOD, VLDB, ICDE, TKDE, KDD, ICLR, WWW, EMNLP, and IJCAI. He is a Senior Member of the IEEE, an ACM Distinguished Speaker, and currently serves as co-Editor-in-Chief of The Knowledge Engineering Review.

\end{IEEEbiography}
\vspace{-14mm}
\begin{IEEEbiography}[{\includegraphics[width=1in,height=1.25in,clip,keepaspectratio]{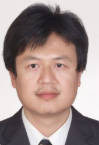}}]{Zhan Shi}
(Member, IEEE) is currently an associate professor in Wuhan National Laboratory for Optoelectronics, Huazhong University of Science and Technology, China. His research interests include distributed storage, cloud storage, and graph storage, and he is currently working on the application of LLMs. He has published multiple papers in major journals and international conferences in these areas, including DAC, ATC, EuroSys, ICPP, ICDCS, CloudCom, CCGrid, SC, ICC, ACM TOS, IEEE TSC, etc.
\end{IEEEbiography}
\vspace{-10mm}
\begin{IEEEbiography}[{\includegraphics[width=1in,height=1.25in,clip,keepaspectratio]{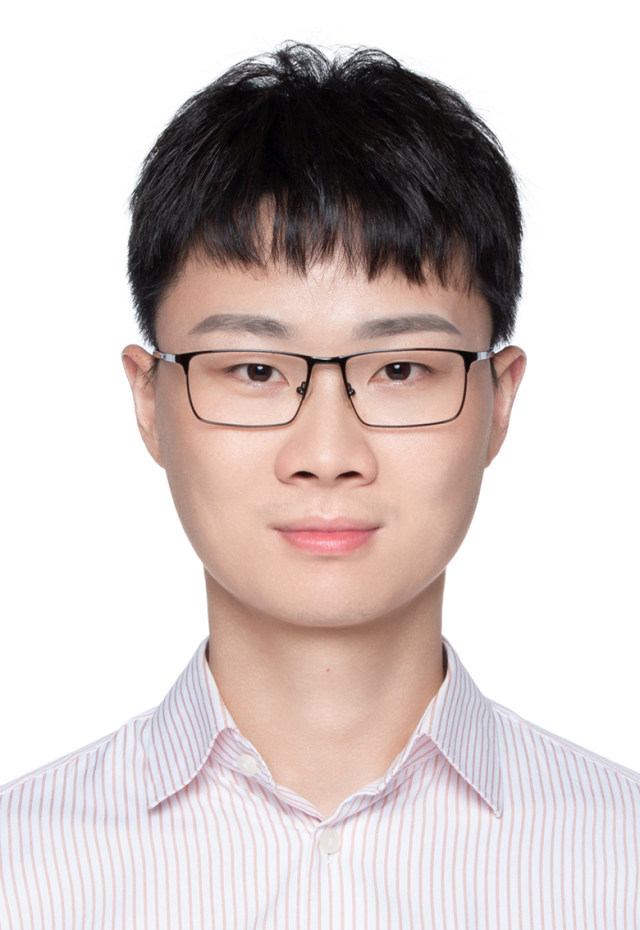}}]{Peng Fang}
received his PhD degree in computer architecture from Huazhong University of Science and Technology, China in 2023. He is currently a postdoctoral researcher with Huazhong University of Science and Technology. His research interests include computer architecture, graph learning, big data analysis, and the application of LLMs. He has several publications in major international conferences and journals, including VLDB, ICDE, ATC, ICPP, IWQoS, SBP-BRiMS, IEEE TKDE, IEEE TBD, FCS, and Physica A.
\end{IEEEbiography}
\vspace{-10mm}
\begin{IEEEbiography}[{\includegraphics[width=1in,height=1.25in,clip,keepaspectratio]{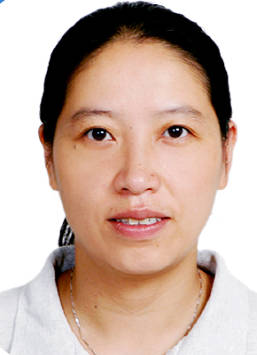}}]{Fang Wang}(Member, IEEE)
received her PhD degree in computer architecture in 2001 from Huazhong University of Science and Technology (HUST), China. She is a professor of computer science and engineering at HUST, China. Her interests include distributed file systems, parallel I/O storage systems, graph processing systems, and the application of LLMs. She has more than 80 publications in major journals and conferences, including IEEE-TC, IEEE-TPDS, IEEE-NSM, ACM TACO, SC, MSST, DATE, HiPC, ICDCS, HPDC, ICCD, ICDE, and ICPP.
\end{IEEEbiography}
\vspace{-10mm}
\begin{IEEEbiography}[{\includegraphics[width=1in,height=1.25in,clip,keepaspectratio]{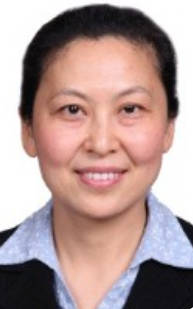}}]{Dan Feng}(Fellow, IEEE)
received the BE, ME, and PhD degrees in Computer Science and Technology from Huazhong University of Science and Technology (HUST), China in 1991, 1994, and 1997, respectively. She is a professor and dean of the School of Computer Science and Technology, HUST. Her research interests include computer architecture, massive storage systems, parallel file systems, and the application of LLMs. She has more than 100 publications in major journals and international conferences, including IEEE-TC, IEEE-TPDS, ACM-TOS, JCST, FAST, USENIX ATC, ICDCS, HPDC, SC, ICS, IPDPS, and ICPP. She is a member of the Association for Computing Machinery and the Chair of the Information Storage Technology Committee, Chinese Computer Academy.
\end{IEEEbiography}

\vfill

\end{document}